\documentclass{article} 
\usepackage{iclr2027_conference,times}

\usepackage{amsmath,amsfonts,bm}

\def\eqref#1{equation~\ref{#1}}

\def\1{\bm{1}}

\DeclareMathAlphabet{\mathsfit}{\encodingdefault}{\sfdefault}{m}{sl}
\SetMathAlphabet{\mathsfit}{bold}{\encodingdefault}{\sfdefault}{bx}{n}

\usepackage{hyperref}
\usepackage{url}
\usepackage[utf8]{inputenc} 
\usepackage[T1]{fontenc}    
\usepackage{hyperref}       
\usepackage{url}            
\usepackage{booktabs}       
\usepackage{amsfonts}       
\usepackage{nicefrac}       
\usepackage{microtype}      
\usepackage{xcolor}         
\usepackage{capt-of}
\usepackage{caption}
\usepackage{enumitem}
\usepackage{xspace}
\usepackage{multirow}
\usepackage[table]{xcolor}
\usepackage{colortbl}
\usepackage{siunitx}
\usepackage{float}
\usepackage{url}
\usepackage{hyperref}
\usepackage{amsmath}
\usepackage{amssymb}
\usepackage{mathtools}
\usepackage{amsthm}
\usepackage{wrapfig}
\usepackage{natbib}
\usepackage{algorithm}
\usepackage{algpseudocode}
\usepackage{graphicx}
\usepackage{subcaption}
\usepackage{makecell}

\title{Which Memories Are Worth Consolidating? Selective Memory Consolidation for Language Model Agents}

\author{%
  \mdseries
  \textbf{Yurui Chang}\textsuperscript{1}\thanks{Work done during an internship at AWS. Corresponding to \texttt{yuruic@psu.edu}.},
  \textbf{Zhengyuan Shen}\textsuperscript{2},
  \textbf{Han Xie}\textsuperscript{2},
  \textbf{Yunyi Zhang}\textsuperscript{2},
  \textbf{Soumya Sanyal}\textsuperscript{2}\\
  \mdseries
  \textbf{Zheng Qi}\textsuperscript{2},
  \textbf{Harper Hua}\textsuperscript{2},
  \textbf{Eti Rastogi}\textsuperscript{2},
  \textbf{Sheng Guan}\textsuperscript{2},
  \textbf{Shuai Wang}\textsuperscript{2},
  \textbf{Jonathan Wu}\textsuperscript{2}\\[3pt]
  \mdseries
  \textsuperscript{1}The Pennsylvania State University
  \qquad
  \textsuperscript{2}Amazon Web Services
}

\newtheorem{proposition}{Proposition}
\newtheorem{corollary}{Corollary}

\newcommand{\gain}[1]{\textcolor{gray}{\tiny $(#1)$}}
\newcommand{\ourmethod}{\textsc{CoMP}\xspace}

\definecolor{compblue}{HTML}{4E79A7}
\definecolor{compbluebg}{HTML}{EAF2F8}
\newcommand{\algblue}[1]{%
  \colorbox{blue!8}{\strut #1}%
}

\iclrfinalcopy 
\begin{document}

\maketitle

\begin{abstract}
External memories enable large language model agents to reuse prior experience, improve exploration, and solve complex interactive tasks more effectively. However, relying on external memory makes agent performance dependent on retrieving appropriate memories, while noisy or conflicting guidance may lead to incorrect actions. Memory consolidation offers an alternative by selectively transferring experience that contributes to further policy improvement into model parameters, turning accumulated memories into reusable capabilities and reducing reliance on retrieval. The key challenge is to identify which memories remain useful for learning as training progresses, since a memory’s usefulness in guiding a rollout does not necessarily translate into further improvement of the memory-free policy. We propose \textbf{Co}nsolidation of \textbf{M}emory into \textbf{P}arameters (\ourmethod), a selective memory consolidation framework that identifies memories whose induced updates can persistently improve the memory-free policy. \ourmethod uses memories to guide trajectory generation and reinforcement learning to consolidate useful behaviors, selecting memories based on whether their induced updates are compatible with memory-free policy improvement. Experiments on ALFWorld, WebShop, and ScienceWorld show that \ourmethod consistently improves memory-free performance over GRPO and memory-augmented baselines. Specifically, \ourmethod achieves relative improvements of up to 16.5\% in ALFWorld average performance and 12.7\% in WebShop task score over GRPO across model scales, while showing potential benefits for generalization to held-out tasks in ScienceWorld.
\end{abstract}

\section{Introduction}

Large language model agents~\citep{wu2023autogen, xi2025rise, niedsgym, wang2024survey,yue2025surveylargelanguagemodel} increasingly rely on external memories to reuse prior experience, procedural knowledge, and task-specific guidance~\citep{packer2023memgpt, wu2025human, hatalis2023memory}. By retrieving relevant memories and incorporating them into the context, agents can avoid repeated failures, improve long-horizon decision-making, and discover successful trajectories more efficiently~\citep{shinn2023reflexion, zhao2024expel, xu2026mem, chang2026forecastcompass}. Memories can provide reusable strategies, highlight common pitfalls, and guide exploration without requiring the model to relearn the same behaviors from scratch. Consequently, external memory has become an important mechanism for improving the adaptability and performance of LLM agents.

However, relying solely on external memory introduces several limitations that may become more pronounced as experience accumulates. As the memory bank expands, the agent must identify relevant information from an increasingly large collection of records. Its performance therefore depends heavily on whether appropriate memories are retrieved and presented at the right time, while noisy or conflicting memories may distract the policy and lead to incorrect actions~\citep{liu2024lost, shi2023large, wang2025retrieval, snell2022learningdistillingcontext}. Maintaining the memory bank and injecting retrieved records into the agent’s context also increase context length, inference cost, and system complexity~\citep{yue2025inference, keles2023computational}. These limitations motivate memory consolidation: training the policy on memory-guided rollouts so that behaviors supported by retrieved memories become part of the model's weights and no longer require retrieval at inference time. This mirrors memory consolidation in humans, where episodic memories are gradually integrated into long-term knowledge~\citep{mcclelland1995there, o2014complementary}.

The key challenge is to identify which memories are worth consolidating at each stage of policy learning. Retrieval-time usefulness alone is insufficient, because a memory may improve the current rollout without inducing a policy update that is beneficial to retain~\citep{Geirhos_2020, wang2026donttellanswertruly,  mindermann2022prioritizedtrainingpointslearnable}. For example, consider an ALFWorld~\citep{shridhar2020alfworld} task in which the agent is instructed to \texttt{put some spraybottle on toilet}, with the target spray bottle located inside a closed cabinet. A memory such as \texttt{open a closed receptacle before retrieving an object from it} can provide a useful learning signal by encouraging a reusable interaction pattern. In contrast, \texttt{the target object is in cabinet 2} may help the current rollout by reducing exploration, yet consolidating the behavior induced by this cue can introduce a spurious preference for a particular location when layouts or object placements change. Importantly, consolidation value is also policy-dependent: once the policy has already acquired a behavior supported by a memory, using that memory to drive further consolidation may provide little additional improvement. Thus, what to consolidate depends not on whether a memory helps at inference time, but on whether its induced update still benefits the current policy, motivating \ourmethod, which uses training signals to keep such memories and filter out the rest.

We propose \textbf{Co}nsolidation of \textbf{M}emory into \textbf{P}arameters (\ourmethod), a selective memory consolidation framework that identifies memories whose induced updates can yield beneficial and persistent improvements in the memory-free policy. \ourmethod uses external memories to guide trajectory generation and consolidates useful behaviors through reinforcement learning, whose reward-driven optimization turns successful memory-guided experience into task-adapted policy capabilities. Rather than selecting memories based solely on their retrieval-time usefulness, \ourmethod estimates whether the update induced by each memory is compatible with improving the current memory-free policy. Updates predicted to provide beneficial policy improvement are consolidated, while memories that do not provide a useful training signal continue to serve only as training-time guidance. For memories selected for consolidation, \ourmethod removes the memory from the prompt during policy optimization, encouraging the policy to reproduce the memory-guided behavior from its parameters alone. We therefore evaluate the resulting policy without external memory so that performance directly reflects the capabilities retained through consolidation, rather than gains attributable to inference-time retrieval. This evaluation setting isolates the effect of parameterized learning and provides a clear measure of whether memory-guided experience has been successfully internalized. Our contributions could be summarized as follows:

\begin{itemize}[leftmargin=*]
\vspace{-5pt}
    \item We formulate selective memory consolidation as the problem of determining which memory-induced updates provide beneficial learning signals for the current policy and are worth retaining in model parameters, rather than treating all retrieved memories as equally suitable for consolidation.
\vspace{-.15em}
    \item  We propose \ourmethod, a reinforcement-learning framework that uses retrieved memories to guide trajectory generation and selectively chooses whether to retain or remove them during policy optimization. For memories selected for consolidation, \ourmethod removes the memory from the prompt while optimizing the policy on the resulting behavior, forcing the policy to reproduce the memory-guided behavior from its parameters alone. This explicitly trains a memory-free policy and therefore removes the need for external memory retrieval at deployment.
\vspace{-.15em}
    \item Across ALFWorld~\citep{shridhar2020alfworld}, WebShop~\citep{yao2022webshop}, and ScienceWorld~\citep{wang-etal-2022-scienceworld}, \ourmethod consistently improves memory-free performance over standard RL and indiscriminate memory consolidation, achieving relative gains of up to 20.3\% on ALFWorld and 12.7\% on WebShop over Group Relative Policy Optimization(GRPO)~\citep{guo2025deepseek}. Moreover, as an additional empirical finding, results on held-out ScienceWorld tasks suggest potential benefits of \ourmethod for generalization beyond the training task.
\end{itemize}

\section{Preliminaries}
\label{sec:preliminaries}

\begin{figure*}[t]
    \centering
    \includegraphics[width=.9\textwidth]{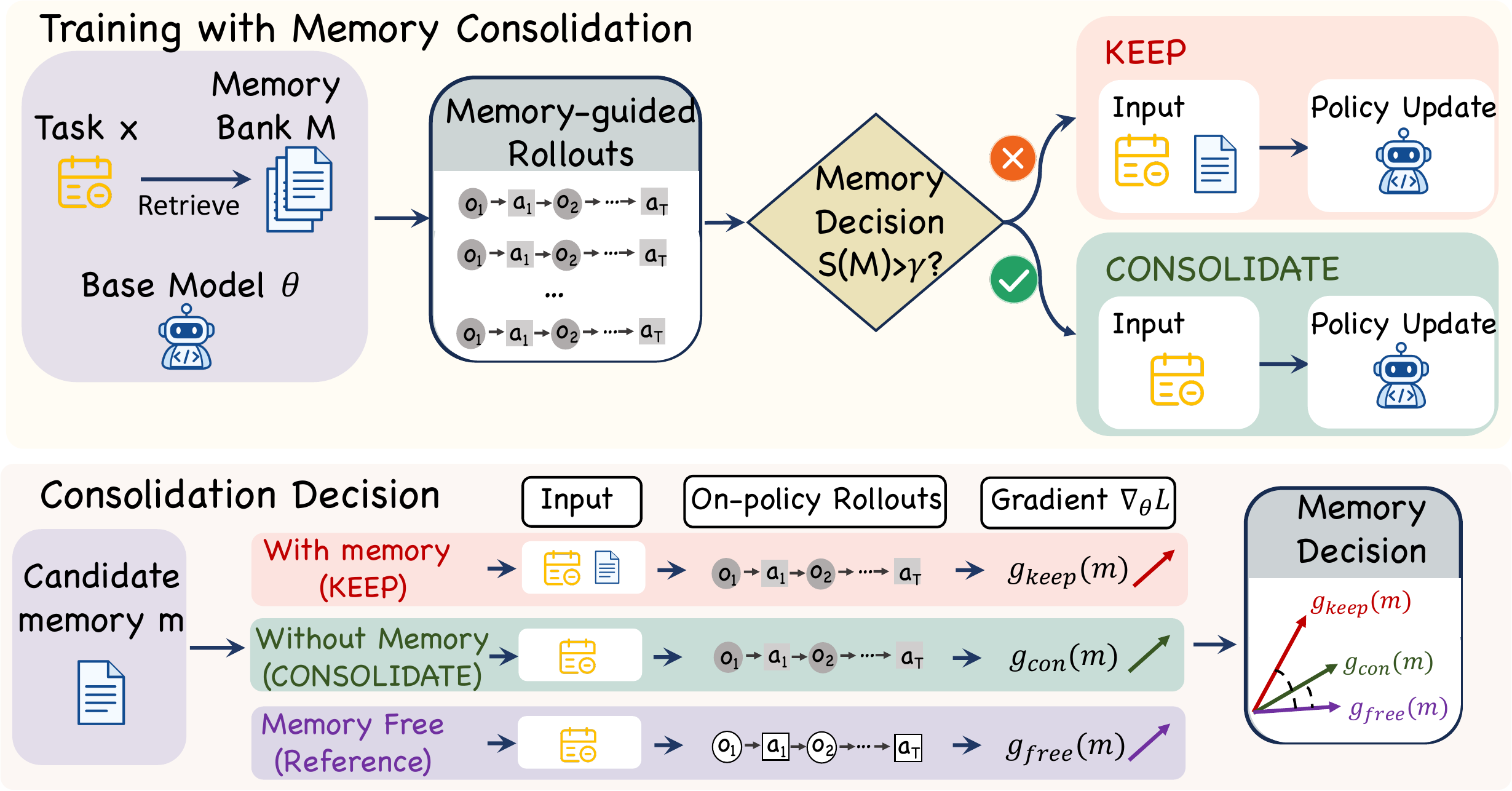}
    \caption{
    Overview of \ourmethod. The upper panel shows memory-guided training with selective consolidation. The lower panel shows how the consolidation decision is made from memory-conditioned and memory-free gradients.
    }
    \label{fig:framework}
    \vspace{-1.5em}
\end{figure*}

\subsection{Agentic Reinforcement Learning}
\label{sec:prelim_agentic_rl}

We consider an LLM agent $\pi_{\theta}$ parameterized by $\theta$ that interacts with an environment to solve a task $x \sim \mathcal{D}$. At interaction step $t$ with the interaction history $h_t$, the agent receives an observation $o_t$ and generates an action $a_t$ according to its policy $a_t \sim \pi_\theta(\cdot \mid h_t)$.
An episode produces a trajectory $\tau = (o_1, a_1, \ldots, o_T, a_T) $
and receives a trajectory-level reward $r(\tau)$. 
The objective of agentic reinforcement learning is to maximize the expected return
\begin{equation}
    J(\theta)
    =
    \mathbb{E}_{x \sim \mathcal{D},\,
    \tau \sim \pi_\theta(\cdot \mid x)}
    \left[
        r(\tau)
    \right].
    \label{eq:agentic_rl_objective}
\end{equation}

We instantiate policy optimization using Group Relative Policy Optimization (GRPO). For each task $x$, GRPO samples a group of $G$ trajectories $\{\tau_i\}_{i=1}^{G}$ and computes the group-relative advantage
$
    \widehat{A}_i =
    \frac{
        r(\tau_i) - \overline{r}
    }{
        s_r + \epsilon_A
    },
    \label{eq:grpo_advantage}
$
where $\overline{r}$ and $s_r$ are the mean and standard deviation of the
rewards within the group. Given a policy context $c$, the token-level
importance ratio is
$
    \rho_{i,t}(\theta;c)
    =
    \frac{
        \pi_\theta(a_{i,t} \mid h_{i,t}, c)
    }{
        \pi_{\theta_{\mathrm{old}}}
        (a_{i,t} \mid h_{i,t}, c)
    }.
$
The GRPO loss is
\begin{align}
    \mathcal{L}_{\mathrm{GRPO}}(\theta;\mathcal{B},c)
    =
    &-
    \frac{1}{G}
    \sum_{i=1}^{G}
    \frac{1}{T_i}
    \sum_{t=1}^{T_i}
    \min
    \Big(
        \rho_{i,t}(\theta;c)\widehat{A}_i,
        \nonumber
        \operatorname{clip}
        \big(
            \rho_{i,t}(\theta;c),
            1-\epsilon_c,
            1+\epsilon_c
        \big)
        \widehat{A}_i
    \Big)
    \nonumber\\
    &+
    \beta
    \mathcal{L}_{\mathrm{KL}}(\theta),
    \label{eq:grpo_objective}
\end{align}
where $\mathcal{B}$ denotes the sampled trajectory group,
$\epsilon_c$ is the clipping coefficient, and $\beta$ controls the
regularization toward a reference policy.

\subsection{Memory-Augmented Training}
\label{sec:prelim_memory_training}

Let $\mathcal{M}=\{m_i\}_{i=1}^N$ denotes an external memory bank, a set of relevant memories $\mathcal{M}_x$ are selected by the retrieval criterion for each task $x$. The retrieved memories are inserted into the policy context, resulting in a memory-augmented policy $\pi_\theta\left(a_t \mid h_t; \mathcal{M}_x \right)$. Conventional memory-augmented training uses the same retrieved memories during both trajectory generation and policy optimization:
\begin{equation}
    \theta^{+}
    =
    \operatorname{Update}
    \left(
        \theta;
        \mathcal{L}_{\mathrm{GRPO}}
        \left(
            \theta;
            \mathcal{B}^{\mathcal{M}},
            \mathcal{M}_x
        \right)
    \right),
    \label{eq:memory_augmented_update}
\end{equation}
where $\mathcal{B}^{\mathcal{M}}$ is a batch of memory-guided trajectories. Such training directly improves the policy while the memories remain in its context. However, the resulting improvements remain tied to the retrieved memories. When the memories are removed at inference time, the policy largely loses the behaviors they supported. \ourmethod instead selectively consolidates memory-guided behaviors into a memory-free policy.

\section{Method}
\label{sec:method}

\ourmethod uses external memories to guide trajectory generation and selectively determines whether their induced behaviors should be consolidated into the policy parameters. For each retrieved memory group, we compare a memory-free update that removes it during optimization with a memory-conditioned update that retains it, using their relative benefit to the memory-free policy to guide consolidation.

\subsection{Consolidation Objective}
\label{sec:memory_score}

Let $\mathcal{M}_x \subseteq \mathcal{M}$ denote the memory group retrieved for task $x$, and let $\mathcal{B}^{\mathcal{M}}_x$ denote the trajectories generated under the full retrieved memory context. Using the same trajectories, rewards, and advantages, we construct two counterfactual policy updates. The \emph{memory-retained update} keeps the retrieved memory group in the policy context:
\begin{equation}
\theta_{\mathrm{keep}}^{+}(\mathcal{M}_x) =
\operatorname{Update}
\left(
\theta;
\mathcal{L}_{\mathrm{keep}}^{\mathcal{M}_x}(\theta)
\right),
\label{eq:keep_update}
\end{equation}
where
$
\mathcal{L}_{\mathrm{keep}}^{\mathcal{M}_x}(\theta)
=
\mathcal{L}_{\mathrm{GRPO}}
\left(
\theta;
\mathcal{B}^{\mathcal{M}}_x,
\mathcal{M}_x
\right).
\label{eq:keep_loss}
$

The \emph{consolidation update} removes the entire retrieved memory group from the policy context:
\begin{equation}
\theta_{\mathrm{con}}^{+}(\mathcal{M}_x)
=
\operatorname{Update}
\left(
\theta;
\mathcal{L}_{\mathrm{con}}^{\mathcal{M}_x}(\theta)
\right),
\label{eq:con_update}
\end{equation}
where
$
\mathcal{L}_{\mathrm{con}}^{\mathcal{M}_x}(\theta)
=
\mathcal{L}_{\mathrm{GRPO}}
\left(
\theta;
\mathcal{B}^{\mathcal{M}}_x,
\varnothing
\right).
\label{eq:con_loss}
$

Thus, both branches learn from the same behavior generated with the retrieved memory group, but differ in whether that group remains visible during policy optimization. Let
\begin{equation}
J_{\varnothing}(\theta)
=
\mathbb{E}_{x \sim \mathcal{D},
\,\tau \sim \pi_\theta(\cdot \mid x,\varnothing)}
\left[
r(\tau)
\right]
\label{eq:memory_free_return}
\end{equation}
denote the expected return without external memory. We define the ideal consolidation worthiness of the retrieved memory group as
\begin{equation}
W_{\theta}(\mathcal{M}_x)
=
J_{\varnothing}
\left(
\theta_{\mathrm{con}}^{+}(\mathcal{M}_x)
\right)
-
J_{\varnothing}
\left(
\theta_{\mathrm{keep}}^{+}(\mathcal{M}_x)
\right).
\label{eq:ideal_relative_score}
\end{equation}
A positive $W_{\theta}(\mathcal{M}_x)$ indicates that removing the retrieved memory group during optimization is expected to produce a better memory-free policy than retaining it as external context. A negative value instead favors keeping the group during optimization. Importantly, Eq.~\ref{eq:ideal_relative_score} compares two update strategies: $W_{\theta}(\mathcal{M}_x)>0$ does not imply improvement over the original policy, only that consolidation is preferable to retention.

Directly evaluating Eq.~\ref{eq:ideal_relative_score} is prohibitively expensive because it would require applying both counterfactual updates and evaluating both resulting policies without memory for every retrieved memory group. We therefore derive an efficient local surrogate.

\subsection{Memory Consolidation Decision}
\label{sec:surrogate_score}

\begin{wrapfigure}{r}{0.4\textwidth}
\vspace{-1em}
\centering
\footnotesize

\begin{minipage}{0.4\textwidth}

{\hrule height 0.7pt}
\vspace{0.4em}

\refstepcounter{algorithm}
\noindent
{\textbf{Algorithm~\thealgorithm}}
\textbf{: Consolidation Decision}
\label{alg:score}

\vspace{0.35em}
{\hrule height 0.5pt}
\vspace{0.2em}

\begin{algorithmic}[1]

\Require Task $x$, retrieved memory group $\mathcal{M}_x$,
policy $\pi_\theta$, threshold $\gamma$

\State
$\mathcal{B}^{\mathcal{M}}_x
\sim
\pi_\theta(\cdot \mid x,\mathcal{M}_x)$

\State Compute
$g_{\mathrm{keep}}^{x}$,
$g_{\mathrm{con}}^{x}$,
and $\widetilde g_{\mathrm{free}}^{x}$

\State
\algblue{$
S_\theta(\mathcal{M}_x)
\gets
\left\langle
\widetilde g_{\mathrm{free}}^{x},
g_{\mathrm{con}}^{x}
-
g_{\mathrm{keep}}^{x}
\right\rangle
$}

\State
\algblue{$
z(\mathcal{M}_x)
\gets
\mathbb{I}\!\left[
S_\theta(\mathcal{M}_x)>\gamma
\right]
$}

\State \Return $z(\mathcal{M}_x)$

\end{algorithmic}

\vspace{0.35em}
{\hrule height 0.7pt}

\end{minipage}

\vspace{1em}
\end{wrapfigure}

Define the parameter displacements induced by the two counterfactual updates as
$\delta\theta_{\mathrm{keep}}(\mathcal{M}_x)$ and
$\delta\theta_{\mathrm{con}}(\mathcal{M}_x)$.
Let $\mathcal{L}_{\varnothing}(\theta)$ denote a differentiable memory-free policy loss whose descent direction locally improves $J_{\varnothing}(\theta)$, and define
$g_{\mathrm{free}}=\nabla_{\theta}\mathcal{L}_{\varnothing}(\theta)$.
A first-order expansion of the two counterfactual policies gives
\begin{equation}
W_{\theta}(\mathcal{M}_x)
\approx
\left\langle
g_{\mathrm{free}},
\delta\theta_{\mathrm{keep}}(\mathcal{M}_x)
-
\delta\theta_{\mathrm{con}}(\mathcal{M}_x)
\right\rangle.
\label{eq:optimizer_aware_surrogate}
\end{equation}
A complete derivation and approximation-error bound are provided in
Appendix~\ref{app:score_derivation}.

In practice, we estimate the memory-free direction using independently sampled rollouts on the same task input. Given the task input $x$ used for the memory-guided trajectories $\mathcal{B}^{\mathcal{M}}_x$, we remove the retrieved memory group from the policy context and generate a separate memory-free batch $\mathcal{B}^{\varnothing}_x$, using its own actions, observations, rewards, and group-relative advantages. This yields a memory-free policy loss
$\widetilde{\mathcal{L}}_{\varnothing}(\theta)$
and gradient $
\widetilde g_{\mathrm{free}}
=
\nabla_{\theta}
\widetilde{\mathcal{L}}_{\varnothing}(\theta).
\label{eq:memory_free_replay_gradient}
$
We similarly approximate the two counterfactual parameter updates using their gradients,
$g_{\mathrm{keep}}^{\mathcal{M}_x}$ and
$g_{\mathrm{con}}^{\mathcal{M}_x}$.
This yields the practical decision signal
\begin{equation}
S_{\theta}(\mathcal{M}_x)
=
\left\langle
\widetilde g_{\mathrm{free}}^x,
g_{\mathrm{con}}^{\mathcal{M}_x}
-
g_{\mathrm{keep}}^{\mathcal{M}_x}
\right\rangle.
\label{eq:practical_consolidation_score}
\end{equation}

We convert this value into a binary consolidation decision. At decision-refresh step $k$, we define
\begin{equation}
z_k(\mathcal{M}_x)
=
\mathbb{I}
\left[
S_{\theta_k}(\mathcal{M}_x)>\gamma
\right],
\label{eq:consolidation_indicator}
\end{equation}
where $\gamma$ is the consolidation threshold and is set to $0$ unless otherwise specified. A retrieved memory group with $z_k(\mathcal{M}_x)=1$ is selected for consolidation, whereas $z_k(\mathcal{M}_x)=0$ indicates that retaining the memory context is currently preferred. Algorithm~\ref{alg:score} summarizes the complete decision procedure.

\begin{wrapfigure}{r}{0.45\textwidth}
\vspace{-2.0em}
\centering
\footnotesize

\begin{minipage}{0.45\textwidth}

{\hrule height 0.7pt}
\vspace{0.35em}

\refstepcounter{algorithm}
\noindent
{\textbf{Algorithm~\thealgorithm}}
\textbf{: \ourmethod}
\label{alg:comp}

\vspace{0.3em}
\hrule
\begin{algorithmic}[1]

\Require $\{\mathcal{X}_k\}_{k=1}^{T}$, memory bank $\mathcal{M}$,
policy $\pi_\theta$, refresh interval $K$

\For{$k=1,\ldots,T$}

    \If{$k\bmod K=0$}
        \State Sample candidate tasks $\mathcal{C}_k$
        \ForAll{$x\in\mathcal{C}_k$}
            \State $\mathcal{M}_x \gets \operatorname{Retrieve}(x,\mathcal{M})$
            \State \algblue{$z(\mathcal{M}_x)
            \gets \operatorname{Decide}
            (x,\mathcal{M}_x,\pi_\theta)$}
        \EndFor
    \EndIf

    \State $\mathcal{U}_k\gets\varnothing$

    \ForAll{$x\in\mathcal{X}_k$}
        \State $\mathcal{M}_x\gets\operatorname{Retrieve}(x,\mathcal{M})$
        \State $\mathcal{B}^{\mathcal M}_x
        \sim\pi_\theta(\cdot\mid x,\mathcal{M}_x)$

        \If{$z(\mathcal{M}_x)=1$}
            \State \algblue{$\mathcal{L}_x
            \gets \mathcal{L}_{\mathrm{con}}
            (\theta;\mathcal{B}^{\mathcal M}_x)$}
        \Else
            \State \algblue{$\mathcal{L}_x
            \gets \mathcal{L}_{\mathrm{keep}}
            (\theta;\mathcal{B}^{\mathcal M}_x,\mathcal{M}_x)$}
        \EndIf

        \State $\mathcal{U}_k
        \gets \mathcal{U}_k\cup\{\mathcal{L}_x\}$
    \EndFor

    \State $\mathcal{L}_k
    \gets\operatorname{Aggregate}(\mathcal{U}_k)$

    \State $\theta
    \gets\operatorname{Update}(\theta;\mathcal{L}_k)$

\EndFor

\State \Return $\pi_{\theta^\star}(\cdot\mid x,\varnothing)$

\end{algorithmic}

\vspace{0.3em}
{\hrule height 0.7pt}

\end{minipage}
\vspace{-4em}
\end{wrapfigure}

\subsection{Selective Memory Consolidation}
\label{sec:selective_memory_consolidation}

Given the consolidation indicator, \ourmethod determines how each memory-guided RL signal is incorporated during policy optimization. For a retrieved memory group $\mathcal{M}_x$, the selective objective is
\begin{align}
\mathcal{L}_{\ourmethod}^{\mathcal{M}_x}(\theta)
=
&
z_k(\mathcal{M}_x)
\mathcal{L}_{\mathrm{con}}^{\mathcal{M}_x}(\theta)
\nonumber\\
&+
\left(
1-z_k(\mathcal{M}_x)
\right)
\mathcal{L}_{\mathrm{keep}}^{\mathcal{M}_x}(\theta).
\label{eq:indicator_selective_loss}
\end{align}
When $z_k(\mathcal{M}_x)=1$, the retrieved memory group is removed from the policy context during optimization, encouraging the memory-guided behavior to be represented in the policy parameters. Otherwise, the memory group is retained as external context during the update.

The consolidation decisions are recomputed every $K$ policy iterations to account for changes in the policy. Between refresh steps, the latest decision assigned to each observed memory group is retained. The indicators are treated as fixed during policy optimization, and gradients are not propagated through either $S_{\theta_k}(\mathcal{M}_x)$ or the indicator function. After training, the final policy is evaluated without external memory so that performance reflects capabilities retained in the policy parameters rather than gains from inference-time retrieval. The full training procedure is provided in Algorithm~\ref{alg:comp}.

In summary, \ourmethod first uses retrieved memories to guide trajectory generation and then decides whether those memories should remain in the policy input during optimization. It compares memory-retained and memory-free updates on the same trajectories and uses a gradient-based gate to select the update better aligned with improving the memory-free policy. These decisions are refreshed throughout training as the policy changes, enabling selective consolidation of memory-guided behaviors into the model parameters.
\section{Experiments}
\subsection{Experimental settings}
\textbf{Models.} 
We use Qwen3-8B~\citep{yang2025qwen3} as the primary backbone for our agent and conduct additional experiments with Qwen3-4B~\citep{yang2025qwen3} and DeepSeek-R1-Distill-Llama-8B~\citep{guo2025deepseek} to evaluate the generality of our method across different model scales and families. Unless otherwise specified, memory generation, memory selection, and policy training are performed using the same backbone model. This setup allows us to examine whether the effectiveness of selective memory consolidation is consistent across models with different capacities and post-training recipes.

\textbf{Datasets.}
We evaluate \ourmethod on three interactive agent benchmarks: ALFWorld~\citep{shridhar2020alfworld}, WebShop~\citep{yao2022webshop}, and ScienceWorld~\citep{wang-etal-2022-scienceworld}, covering household manipulation, web navigation, and scientific reasoning, respectively. Memories are constructed from the model's own rollouts through iterative reflection and distillation (Appendix~\ref{sec:mem_construct}). We evaluate the trained policy without memory to measure whether memory-induced behaviors are retained in the model parameters, and use ScienceWorld to further assess generalization beyond the training tasks.

\textbf{Baselines.} We compare \ourmethod with two groups of baselines. \textbf{Memory-free baselines} include \textsc{Base}, the backbone model without external memory or task-specific training, and \textsc{GRPO}~\citep{shao2024deepseekmath}, which optimizes the policy using environment rewards alone. \textbf{Memory-augmented baselines} include \textsc{Base w/ Memory}, which directly retrieves external memories at inference time; \textsc{ExpeL}~\citep{zhao2024expel} and \textsc{Reflexion}~\citep{shinn2023reflexion}, which leverage accumulated experience or reflection; and \textsc{MemRL}~\citep{zhang2026memrl}, which learns memory utility from environmental feedback while keeping the model parameters frozen. We also compare with training-based methods, including \textsc{GRPO w/ Memory}, which retains retrieved memories during policy optimization; \textsc{SkillRL}~\citep{xia2026skillrl}, which jointly evolves a skill library and the agent policy; and \textsc{SDAR}~\citep{sdar}, which uses skill-conditioned guidance for on-policy self-distillation. These comparisons distinguish selective memory consolidation from inference-time retrieval, non-parametric memory learning, and alternative ways of incorporating external memory or skills during policy optimization.

\subsection{Main Results}
Table~\ref{tab:main_results} reports the performance on ALFWorld and WebShop using models from the Qwen family with the vairance analysis presented in Appendix~\ref{sec:variance}. Additional results on DeepSeek-R1-Distill-Llama-8B are provided in Appendix~\ref{sec:deepseek}. Further sensitivity analysis on the number of retrieved memories is presented in Appendix~\ref{sec:sensitivity}.

\begin{table*}[htp]
\centering
\resizebox{\linewidth}{!}{%
\begin{tabular}{clccccccccc}
\toprule
&
& \multicolumn{7}{c}{\textbf{ALFWorld}}
& \multicolumn{2}{c}{\textbf{WebShop}} \\
\cmidrule(lr){3-9} \cmidrule(lr){10-11}
\textbf{Model}
& \textbf{Method}
& \textbf{Place}
& \textbf{Cool}
& \textbf{Clean}
& \textbf{Heat}
& \textbf{Pick2}
& \textbf{Light}
& \textbf{Avg.}
& \textbf{Task Score}
& \textbf{Success Rate} \\
\midrule

\multirow{10}{*}{\rotatebox[origin=c]{90}{\textit{Qwen3-8B}}}
& \multicolumn{10}{l}{\textit{Inference-based}} \\
& Base
& 95.8 & 38.1 & 45.2 & 43.5 & 17.6 & 44.4 & 
49.3 & 35.7 & 8.4 \\
& Base w/ Memory
& 91.7\gain{-4.1} & 52.4\gain{+14.3} & 58.0\gain{+12.8} & 69.6\gain{+26.1} & 29.4\gain{+11.8} & 44.4\gain{0.0} & 59.7\gain{+10.4} & 49.9\gain{+14.2} & 11.2\gain{+2.8} \\
& ExpeL
& 91.7\gain{-4.1} & 38.1\gain{0.0} & 32.3\gain{-12.9} & 52.2\gain{+8.7} & 5.9\gain{-11.7} & 44.4\gain{0.0} & 45.5\gain{-3.8} & 42.5\gain{+6.8} & 13.0\gain{+4.6} \\
& Reflexion
& 87.5\gain{-8.3} & 76.2\gain{+38.1} & 71.0\gain{+25.8} & 47.8\gain{+4.3} & 11.8\gain{-5.8} & 55.6\gain{+11.2} & 61.2\gain{+11.9} & 42.3\gain{+6.6} & 11.8\gain{+3.4} \\

\cmidrule(lr){2-11}
& \multicolumn{10}{l}{\textit{Training-based}} \\
& GRPO
& 91.7\gain{-4.1} & 76.2\gain{+38.1} & 77.4\gain{+32.2} & 65.2\gain{+21.7} & 64.7\gain{+47.1} & 83.3\gain{+38.9} & 76.9\gain{+27.6} & 75.0\gain{+39.3} & 54.4\gain{+46.0} \\
& GRPO w/ Memory
& 87.5\gain{-8.3} & 71.4\gain{+33.3} & 61.3\gain{+16.1} & 82.6\gain{+39.1} & 76.5\gain{+58.9} & 83.3\gain{+38.9} & 76.1\gain{+26.8} & 79.3\gain{+43.6} & 47.6\gain{+39.2} \\
& SkillRL
& 91.2\gain{-4.6} & 95.2\gain{+57.1} & 77.4\gain{+32.2} & 73.9\gain{+30.4} & 64.7\gain{+47.1} & 77.8\gain{+33.4} & 80.6\gain{+31.3} & 70.5\gain{+34.8} & 49.2\gain{+40.8} \\
& MemRL
& 79.1\gain{-16.7} & 71.4\gain{+33.3} & 74.1\gain{+28.9} & 43.4\gain{-0.1} & 88.2\gain{+70.6} & 72.2\gain{+27.8} & 70.9\gain{+21.6} & 48.2\gain{+12.5} & 18.0\gain{+9.6} \\
& SDAR
& 95.8\gain{0.0} & 76.2\gain{+38.1} & 61.3\gain{+16.1} & 56.5\gain{+13.0} & 23.5\gain{+5.9} & 61.1\gain{+16.7} & 64.2\gain{+14.9} & 64.8\gain{+29.1} & 44.0\gain{+35.6} \\
\rowcolor{blue!8}
& \textbf{\ourmethod}
& \textbf{100.0}\gain{+4.2} & 81.0\gain{+42.9} & \textbf{83.9}\gain{+38.7} & \textbf{95.7}\gain{+52.2}
& 82.4\gain{+64.8} & \textbf{94.4}\gain{+50.0} & \textbf{89.6}\gain{+40.3}
& \textbf{80.1}\gain{+44.4} & \textbf{59.4}\gain{+51.0} \\

\midrule

\multirow{10}{*}{\rotatebox[origin=c]{90}{\textit{Qwen3-4B}}}
& \multicolumn{10}{l}{\textit{Inference-based}} \\
& Base
& 79.2 & 23.8 & 29.0 & 39.1 & 5.9 & 0.0 & 32.1 & 26.8 & 10.6 \\
& Base w/ Memory
& 83.3\gain{+4.1} & 19.0\gain{-4.8} & 52.6\gain{+23.6} & 56.5\gain{+17.4} & 0.0\gain{-5.9} & 5.6\gain{+5.6} & 40.3\gain{+8.2} & 46.9\gain{+20.1} & 18.2\gain{+7.6} \\
& ExpeL
& 79.2\gain{0.0} & 19.1\gain{-4.7} & 41.9\gain{+12.9} & 52.2\gain{+13.1} & 79.2\gain{+73.3} & 16.7\gain{+16.7} & 38.8\gain{+6.7} & 42.5\gain{+15.7} & 11.4\gain{+0.8} \\
& Reflexion
& 83.3\gain{+4.1} & 38.1\gain{+14.3} & 38.7\gain{+9.7} & 73.9\gain{+34.8} & 5.9\gain{0.0} & 72.2\gain{+72.2} & 53.0\gain{+20.9} & 33.1\gain{+6.3} & 18.0\gain{+7.4} \\

\cmidrule(lr){2-11}
& \multicolumn{10}{l}{\textit{Training-based}} \\
& GRPO
& 100.0\gain{+20.8} & 76.2\gain{+52.4} & 74.2\gain{+45.2} & 73.9\gain{+34.8} & 29.4\gain{+23.5} & 66.7\gain{+66.7} & 72.4\gain{+40.3} & 65.4\gain{+38.6} & 53.4\gain{+42.8} \\
& GRPO w/ Memory
& 91.7\gain{+12.5} & 76.2\gain{+52.4} & 54.8\gain{+25.8} & 78.3\gain{+39.2} & 35.3\gain{+29.4} & 83.3\gain{+83.3} & 70.2\gain{+38.1} & 65.5\gain{+38.7} & 49.2\gain{+38.6} \\
& SkillRL
& 100.0\gain{+20.8} & 85.7\gain{+61.9} & 77.4\gain{+48.4} & 60.9\gain{+21.8} & 35.3\gain{+29.4} & 61.1\gain{+61.1} & 72.4\gain{+40.3} & 71.3\gain{+44.5} & 47.4\gain{+36.8} \\
& MemRL
& 66.7\gain{-12.5} & 66.7\gain{+42.9} & 77.4\gain{+48.4} & 60.8\gain{+21.7} & 82.3\gain{+76.4} & 50.0\gain{+50.0} & 67.9\gain{+35.8} & 25.4\gain{-1.4} & 20.0\gain{+9.4} \\
& SDAR
& 70.8\gain{-8.4} & 28.6\gain{+4.8} & 29.0\gain{0.0} & 34.8\gain{-4.3} & 23.5\gain{+17.6} & 55.6\gain{+55.6} & 40.3\gain{+8.2} & 61.5\gain{+34.7} & 42.0\gain{+31.4} \\
\rowcolor{blue!8}
& \textbf{\ourmethod}
& \textbf{100.0}\gain{+20.8} & \textbf{90.5}\gain{+66.7} & 67.7\gain{+38.7} & \textbf{78.3}\gain{+39.2}
& \textbf{64.7}\gain{+58.8} & \textbf{94.4}\gain{+94.4} & \textbf{82.1}\gain{+50.0}
& \textbf{73.7}\gain{+46.9} & \textbf{58.2}\gain{+47.6} \\

\bottomrule
\end{tabular}
}
\vspace{-4pt}
\caption{Performance comparison on ALFWorld and WebShop. Small gray figures in parentheses show each method's difference from \textit{Base} within the same model.}
\label{tab:main_results}
\end{table*}

\vspace{-1pt}
\textbf{Consistent improvements over strong training baselines.} Our method consistently outperforms vanilla GRPO and other training-based baselines, showing that the gains cannot be attributed solely to additional policy optimization. For example, on Qwen3-8B, our method achieves an ALFWorld average of 89.6, compared with 74.5 for GRPO and 80.6 for SkillRL. The improvements are observed across multiple task categories, suggesting that selective consolidation captures broadly useful behaviors rather than overfitting to a specific interaction type.
\vspace{-1pt}
\textbf{Robustness across model scales and families.}
The effectiveness of selective memory consolidation remains consistent across different model capacities and architectures. In addition to Qwen3 models, we observe clear improvements on DeepSeek-R1-Distill-Llama-8B, where our method increases the ALFWorld average from 44.3 with GRPO to 54.5. This indicates that the proposed consolidation mechanism is not tied to a particular backbone and can generalize across different model families.
\vspace{-1pt}
\textbf{Generalization across agent environments.}
The benefits of selective consolidation also extend beyond ALFWorld to WebShop, despite the substantial differences in task structure and interaction patterns between the two environments. For example, with Qwen3-4B, our method improves the WebShop task score from 65.4 with GRPO to 73.7, while also improving the success rate from 53.4 to 58.2. These results suggest that selectively consolidating useful memory-induced behaviors provides persistent improvements across diverse agent environments without requiring external memory at deployment.

\vspace{-4pt}
\subsection{Comparison with Alternative Consolidation Criteria}

\vspace{-.5em}
\paragraph{Effect of memory selection strategies.}
We investigate whether the performance gain comes from the proposed consolidation criterion or simply from exposing the policy to additional memories. 
\begin{wrapfigure}{r}{0.55\columnwidth}
\vspace{1em}
\centering
\includegraphics[width=0.5\columnwidth]{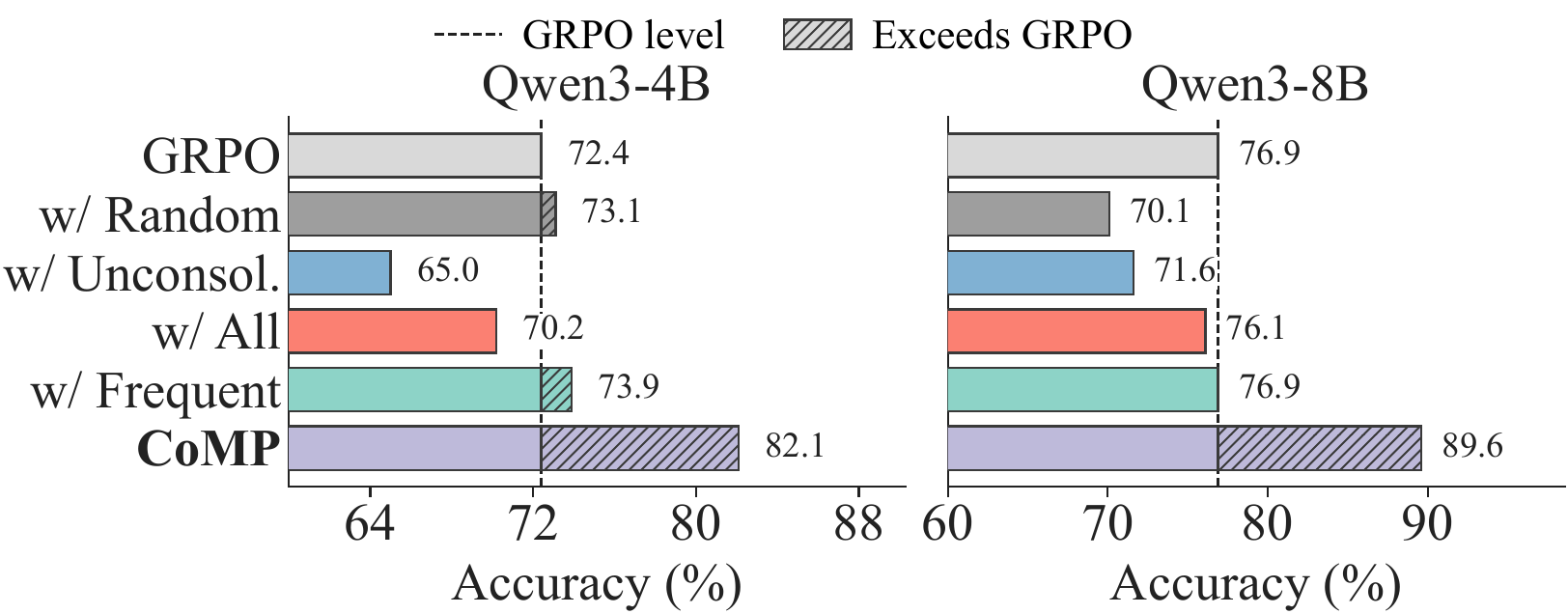}
\vspace{-1em}
\caption{Accuracy comparison against the GRPO baseline on Qwen3-4B and Qwen3-8B.}
\label{fig:grpo_comparison_hbar}
\vspace{-1em}
\end{wrapfigure}
Figure~\ref{fig:grpo_comparison_hbar} compares our method with several alternative ways of constructing the cumulative consolidation set. \emph{Random Memories} randomly selects memories for consolidation, \emph{Frequent Memories} selects the six most frequently retrieved memories at each selection step, matching the number of memories initially selected by \ourmethod, and \emph{Unconsolidated Memories} instead consolidates memories excluded by our criterion. We also consider \emph{All Memories}, which removes selection entirely and consolidates every available memory. 
Our method consistently achieves the best performance. In particular, on Qwen3-8B, consolidating all memories reaches 76.1 and consolidating the complementary unconsolidated set reaches only 71.6, compared with 89.6 for our method. Similar trends are observed on Qwen3-4B, where random, frequency-based, and indiscriminate consolidation all fail to improve over GRPO. These results indicate that the benefit does not arise merely from consolidating more memories; rather, \emph{which} memories are consolidated is critical for persistent policy improvement.

\begin{wrapfigure}{r}{0.55\textwidth}
\vspace{-1em}
\centering
\begin{subfigure}[t]{0.5\linewidth}
    \centering
    \includegraphics[width=\linewidth]{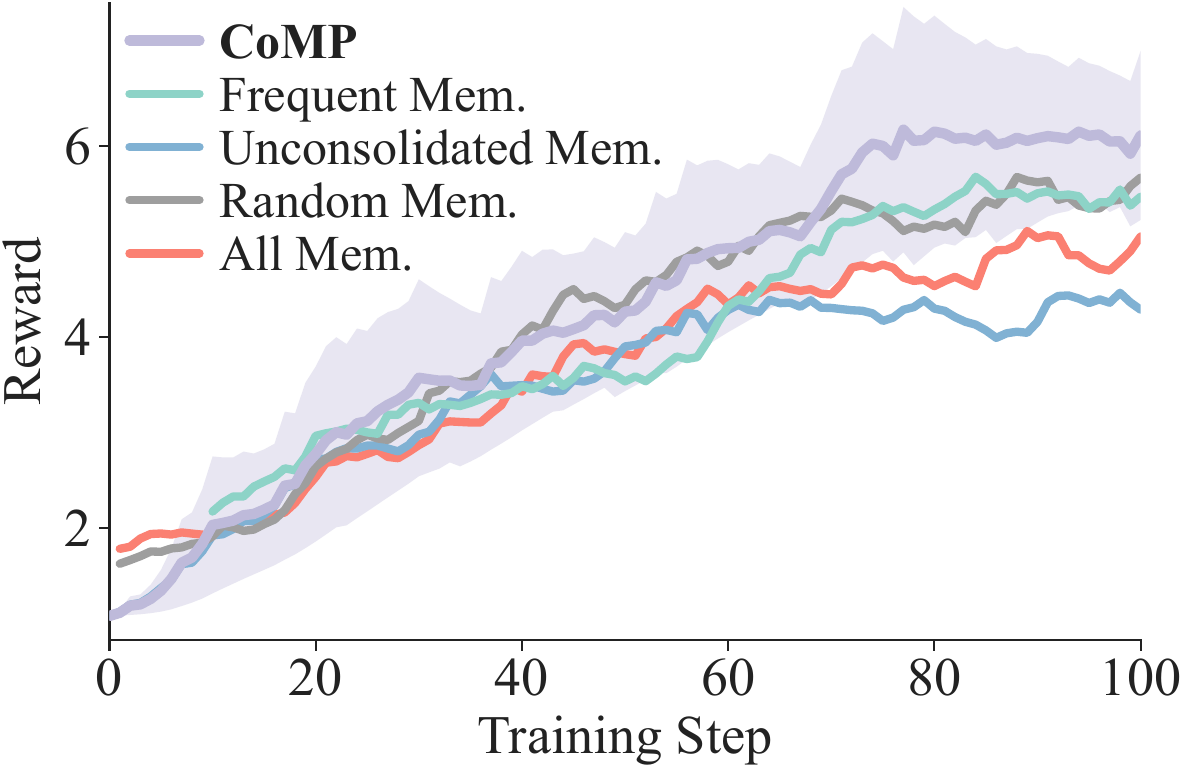}
    \caption{Training reward dynamics.}
    \label{fig:reward_dynamics}
\end{subfigure}
\hfill
\begin{subfigure}[t]{0.48\linewidth}
    \centering
    \includegraphics[width=\linewidth]{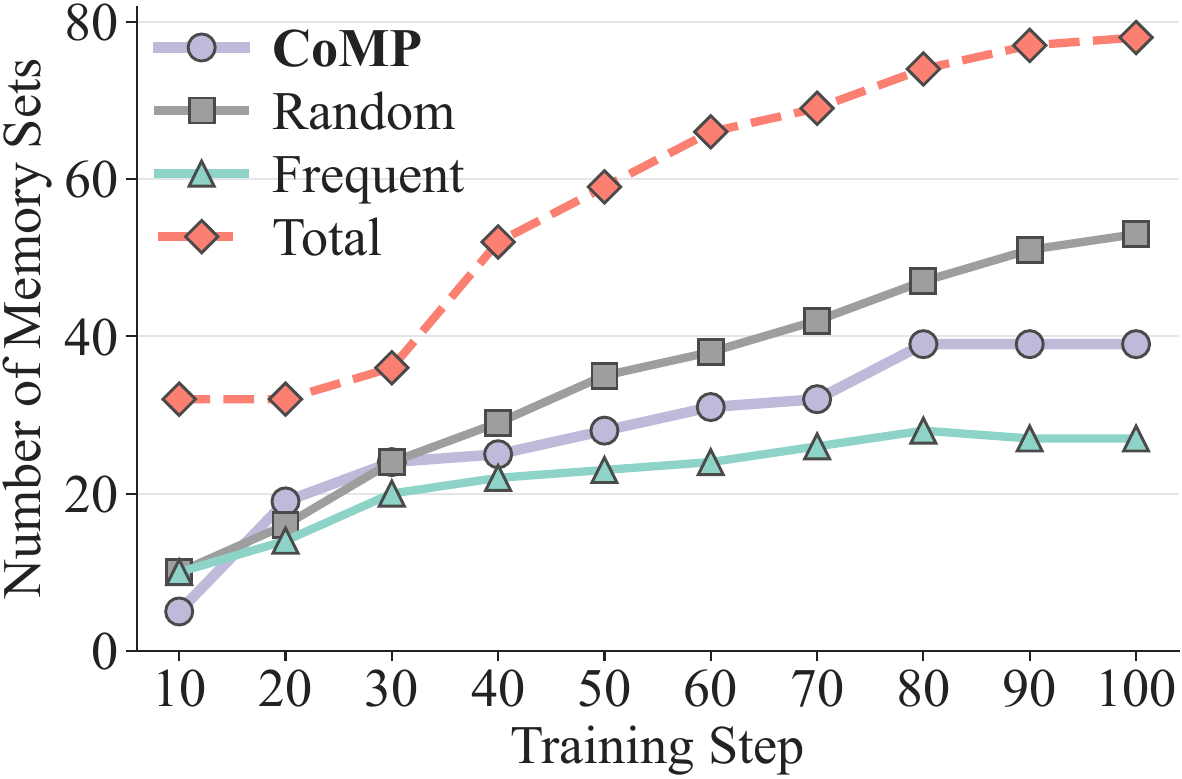}
    \caption{Memory set dynamics.}
    \label{fig:memory_sets_dynamics}
\end{subfigure}
\vspace{-0.5em}
\caption{
Comparison of different memory selection strategies on ALFWorld.
(a) Training reward dynamics on Qwen3-4B.
(b) Evolution of the cumulative memory sets selected by different strategies.
}

\label{fig:memory_selection_analysis}
\end{wrapfigure}
\vspace{-1.5em}
\paragraph{Training and memory-set dynamics.}
Figure~\ref{fig:reward_dynamics} further shows how different memory selection strategies affect the optimization process. Our method improves more rapidly and reaches a substantially higher training reward than random, frequent, and unconsolidated-memory selection, with the gap becoming particularly pronounced in the later stages of training. While the alternative strategies largely plateau at lower reward levels, our method continues to improve, suggesting that selecting consolidation-worthy memories provides more effective learning signals throughout training. Figure~\ref{fig:memory_sets_dynamics} provides a complementary view of how the corresponding memory sets evolve. As the total memory pool continuously grows, the set selected by our method remains substantially smaller than the full pool and grows more conservatively than the random selection set. By the end of training, fewer than half of the available memories are selected for consolidation, yet this compact set yields both higher training rewards and better final performance. Meanwhile, the frequent-memory set quickly saturates around a small subset of repeatedly retrieved memories, but does not provide comparable gains. Together, these results show that the effectiveness of our method is driven neither by consolidating more memories nor by simply prioritizing frequently retrieved ones, but by selectively identifying memories that induce beneficial and persistent policy updates.

\subsection{Ablation Study}
\vspace{-.5em}
We ablate the consolidation criterion in \ourmethod by replacing the proposed directional compatibility signal with two alternative selection signals while keeping the remaining training procedure unchanged. \emph{Advantage Magnitude} selects memories associated with the highest-advantage rollouts, testing whether stronger reward-based learning signals alone are sufficient for identifying memories worth consolidating. \emph{Gradient Magnitude} instead selects memories with the largest memory-free consolidation gradient $\|g_{\text{con}}^m\|$, testing whether a stronger parameter-update signal is sufficient without considering its direction. In contrast, the full \ourmethod selects memories according to the compatibility between the memory-induced update and the memory-free learning direction.

As shown in Table~\ref{tab:consolidation_criterion}, removing directional compatibility leads to clear performance degradation. Advantage-magnitude selection achieves an average performance of 64.2, while gradient-magnitude selection reaches 72.4, compared with 82.1 for the full method. Although both alternatives capture the strength of the learning signal, neither determines whether the induced update moves the policy in a beneficial memory-free direction. This ablation therefore confirms that the directional information in our consolidation criterion is critical for identifying memories that can be effectively retained.
\begin{table}[!h]
\centering
\resizebox{.8\linewidth}{!}{%
\begin{tabular}{lcccccc|c}
\toprule
\textbf{Method} 
& \textbf{Place} 
& \textbf{Cool} 
& \textbf{Clean} 
& \textbf{Heat} 
& \textbf{Pick2} 
& \textbf{Light}
& \textbf{Avg.} \\
\midrule
Advantage Magnitude
& 100.0 & 57.1 & 54.8 & 56.5 & 23.5 & 88.9 & 64.2 \\
Gradient Magnitude
& 95.8 & 85.7 & 80.6 & 87.0 & 11.8 & 50.0 & 72.4 \\
\rowcolor{blue!8}
\textbf{\ourmethod}
& 100.0 & 90.5 & 67.7 & 78.3 & 64.7 & 94.4 & \textbf{82.1} \\
\bottomrule
\end{tabular}
}
\caption{Ablation study of different criteria components.}
\vspace{-10pt}
\label{tab:consolidation_criterion}
\end{table}

\vspace{-4pt}
\subsection{Adaptation on Out-of-distribution Dataset}
We further evaluate whether the learned policy generalizes beyond the training task using ScienceWorld. We train on \texttt{identify-life-stages-2} and evaluate on two held-out tasks with different degrees of distribution shift. We treat \texttt{lifespan-shortest-lived} as the \emph{Near-OOD} task because it remains within a closely related biological domain, while \texttt{test-conductivity} serves as the \emph{Far-OOD} task because it requires substantially different scientific knowledge and interaction patterns. As shown in the results, standard GRPO improves performance on the source task from 0.2 to 20.0, but does not yield corresponding transfer, with performance decreasing from 56.3 to 50.0 on Near-OOD and from 14.5 to 7.0 on Far-OOD relative to the base model. In contrast, \ourmethod improves source-task performance to 36.8 while also achieving 76.3 on Near-OOD and 32.0 on Far-OOD. These results provide evidence that selective memory consolidation can promote more transferable behaviors, mitigating over-specialization to the training task and improving performance under distribution shifts.
\begin{table}[!htp]
\centering
\setlength{\tabcolsep}{5pt}
\begin{tabular}{lccc}
\toprule
\textbf{Method}
& \makecell{\textbf{Source}\\\texttt{identify-life-}\\\texttt{stages-2}}
& \makecell{\textbf{Near-OOD}\\\texttt{lifespan-}\\\texttt{shortest-lived}}
& \makecell{\textbf{Far-OOD}\\\texttt{test-}\\\texttt{conductivity}} \\
\midrule
Base
& 0.2 & 56.3 & 14.5 \\
GRPO
& 20.0 & 50.0 & 7.0 \\
\rowcolor{blue!8}
\textbf{\ourmethod}
& 36.8 & 76.3 & 32.0 \\
\bottomrule
\end{tabular}
\caption{OOD generalization results on ScienceWorld.}
\vspace{-1em}
\label{tab:scienceworld_ood}
\end{table}

\vspace{-1em}
\subsection{Case study}

\begin{figure*}[!hbpt]
    \centering
    \vspace{-5pt}
    \includegraphics[width=.8\textwidth]{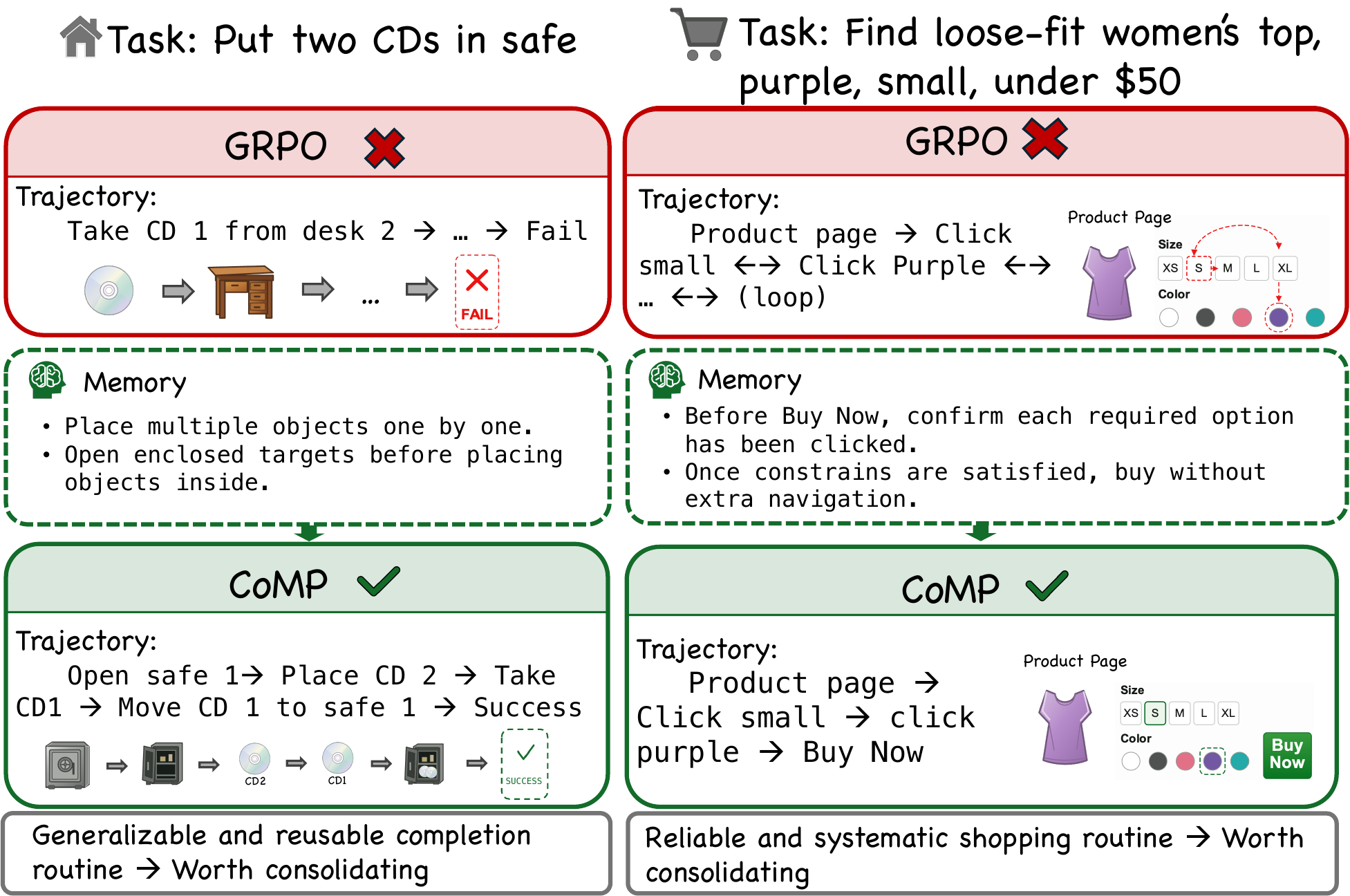}
    \caption{
    Case study of consolidated memories in Alfworld and Webshop dataset.}
    \vspace{-2em}
    \label{fig:case_study1}
\end{figure*}

Figure~\ref{fig:case_study1} illustrates two examples of memories consolidated by \ourmethod and the corresponding policy behaviors in ALFWorld and WebShop. \ourmethod selects memories based on training signals that assess whether their induced updates improve the memory-free policy. In ALFWorld, the illustrated memory describes placing multiple objects one at a time and opening an enclosed target before placing objects inside. \ourmethod's successful trajectory follows this procedure by opening the safe and storing the two CDs sequentially, whereas GRPO fails to complete the task. In WebShop, the memory emphasizes confirming the required options before purchasing and proceeding to checkout once the constraints are satisfied. \ourmethod selects the required size and color and completes the purchase, while GRPO repeatedly switches between options without completing the task. These examples show how memories selected through training signals can encode useful procedural guidance, including action ordering, constraint satisfaction, and task completion. In both cases, \ourmethod's behavior reflects the guidance in the selected memories. These examples illustrate how memory selection based on training signals can help agents learn useful routines and execute them without external memory.

\section{Related Work}
\paragraph{Group Relative Policy Optimization.}
Group Relative Policy Optimization (GRPO) was introduced by DeepSeekMath as a critic-free alternative to Proximal Policy Optimization (PPO) for LLM post-training~\citep{schulman2017proximal, shao2024deepseekmath} to improve the model's reasoning ability~\citep{yue2025toollibgenscalableautomatictool, xie2025logic} and has since been widely adopted across a range of applications~\citep{hua-etal-2026-sql, gao2026core, jacob2025qa, zhang2026trainlesslearnmore, li2026boundrlefficientstructuredtext}. For each prompt, GRPO samples a group of responses and estimates their advantages by normalizing rewards within the group, thereby avoiding a separately trained value model and reducing the memory overhead of policy optimization. DeepSeek-R1-Zero subsequently demonstrated that large-scale GRPO-based reinforcement learning with verifiable rewards can elicit complex reasoning behaviors without supervised reasoning trajectories~\citep{guo2025deepseek}. Follow-up work has improved the scalability and credit assignment of group-based policy optimization. DAPO introduces decoupled clipping, dynamic sampling, token-level policy gradients, and overlong-reward shaping for stable large-scale reasoning training~\citep{yu2025dapo}, while GiGPO constructs both episode-level and step level relative advantages to support fine-grained credit assignment in multi-turn agent environments~\citep{ffeng2025gigpo}. These studies primarily focus on improving the policy optimization objective or its advantage estimator. In contrast, \ourmethod adopts GRPO as the underlying optimizer and studies an orthogonal problem: how memory-conditioned trajectories should be used to train a policy that no longer requires external memory at inference time.
\paragraph{Memory-Augmented LLM Agents.} Existing memory-based LLM agents can be broadly divided into methods that keep the model parameters fixed and methods that incorporate external memory or skills into policy training~\citep{zhang2026g, fang2026memp, yu2026agentic}. In the former category, Reflexion~\citep{shinn2023reflexion} stores verbal self-feedback in an episodic memory buffer, ExpeL~\citep{zhao2024expel} extracts transferable insights from past trajectories, and Mem0~\citep{chhikara2025mem0} dynamically extracts, organizes, and retrieves salient long-term memories. MemRL~\citep{zhang2026memrl} further learns utility values over episodic memories through non-parametric runtime reinforcement learning while keeping the underlying LLM frozen~\citep{zhang2026memrl}. These approaches improve agent behavior through external retrieval rather than persistent changes to the model parameters. Training-based approaches instead couple memory or skill use with policy optimization. SkillRL recursively co-evolves a retrieved skill bank and the agent policy~\citep{xia2026skillrl}. \ourmethod explicitly compares the policy-update consequences of removing versus retaining each memory and selectively consolidates the memories predicted to better support the final memory-free policy.

\section{Conclusion}
We introduced \ourmethod, a selective memory consolidation framework that transfers reusable experience into model parameters. Our central contribution is a selection principle aligned with the goal of consolidation: choosing memories whose induced updates improve the memory-free policy. This criterion connects memory selection directly to learned behavior, enabling agents to internalize useful experience without requiring continued retrieval. Across ALFWorld, WebShop, and ScienceWorld, \ourmethod outperforms GRPO and indiscriminate consolidation, demonstrating that selecting which memories to consolidate is essential to realizing their learning value. These findings establish selective consolidation as a promising approach to turning accumulated experience into lasting agent capabilities without continued access to external memory.

\newpage
\bibliography{reference}
\bibliographystyle{iclr2027_conference}

\newpage
\appendix


\section{Derivation of the Memory Consolidation Gate}
\label{app:score_derivation}

This appendix derives the local surrogate used by \ourmethod. Unlike and absolute memory-benefit score, our target compares two counterfactual policy updates: removing a candidate memory during policy optimization and
retaining that memory as external training context. Both resulting policies are evaluated without memory.

\subsection{Relative Consolidation Objective}
\label{app:relative_objective}

For a retrieved memory group $\mathcal{M}_x$, define the two counterfactual parameter displacements as
\begin{equation}
\delta\theta_{\mathrm{con}}(\mathcal{M}_x)
=
\theta_{\mathrm{con}}^{+}(\mathcal{M}_x)-\theta
\end{equation}
and
\begin{equation}
\delta\theta_{\mathrm{keep}}(\mathcal{M}_x)
=
\theta_{\mathrm{keep}}^{+}(\mathcal{M}_x)-\theta.
\end{equation}
The exact consolidation worthiness is
\begin{align}
W_{\theta}(\mathcal{M}_x)
= J_{\varnothing}
\left(
\theta+\delta\theta_{\mathrm{con}}(\mathcal{M}_x)
\right)-J_{\varnothing}
\left(
\theta+\delta\theta_{\mathrm{keep}}(\mathcal{M}_x)
\right).
\label{eq:appendix_exact_score}
\end{align}
Let $\mathcal{L}_{\varnothing}(\theta)=-J_{\varnothing}(\theta) $ denote the ideal memory-free loss. Equation~\ref{eq:appendix_exact_score} can equivalently be written as
\begin{align}
W_{\theta}(\mathcal{M}_x)=
\mathcal{L}_{\varnothing}
\left(
\theta+\delta\theta_{\mathrm{keep}}(\mathcal{M}_x)
\right) -
\mathcal{L}_{\varnothing}
\left(
\theta+\delta\theta_{\mathrm{con}}(\mathcal{M}_x)
\right).
\label{eq:score_in_loss_form}
\end{align}

\subsection{First-Order Approximation}
\label{app:first_order_approximation}

\begin{proposition}
\label{prop:first_order_relative}
Suppose that $\mathcal{L}_{\varnothing}$ has an $L$-Lipschitz continuous gradient in a neighborhood containing
$\theta+\delta\theta_{\mathrm{con}}(\mathcal{M}_x)$ and
$\theta+\delta\theta_{\mathrm{keep}}(\mathcal{M}_x)$.
Let
\begin{equation}
g_{\mathrm{free}}
=
\nabla_{\theta}\mathcal{L}_{\varnothing}(\theta).
\end{equation}
Then
\begin{align}
W_{\theta}(\mathcal{M}_x)
=
&
\left\langle
g_{\mathrm{free}},
\delta\theta_{\mathrm{keep}}(\mathcal{M}_x)
-
\delta\theta_{\mathrm{con}}(\mathcal{M}_x)
\right\rangle
+
\mathcal{R}_{\mathcal{M}_x},
\label{eq:relative_first_order_expansion}
\end{align}
where
\begin{align}
\left|\mathcal{R}_{\mathcal{M}_x}\right|
\leq
\frac{L}{2}
\Big(
\left\|
\delta\theta_{\mathrm{keep}}(\mathcal{M}_x)
\right\|_2^2
+
\left\|
\delta\theta_{\mathrm{con}}(\mathcal{M}_x)
\right\|_2^2
\Big).
\label{eq:relative_remainder_bound}
\end{align}
\end{proposition}

\begin{proof}
By the first-order Taylor expansion of
$\mathcal{L}_{\varnothing}$ around $\theta$,
\begin{align}
\mathcal{L}_{\varnothing}
\left(
\theta+\delta\theta_{\mathrm{keep}}(\mathcal{M}_x)
\right)
=
&
\mathcal{L}_{\varnothing}(\theta)
+
\left\langle
g_{\mathrm{free}},
\delta\theta_{\mathrm{keep}}(\mathcal{M}_x)
\right\rangle
\nonumber\\
&+
r_{\mathrm{keep}}(\mathcal{M}_x),
\label{eq:keep_taylor}
\end{align}
where
\begin{equation}
\left|
r_{\mathrm{keep}}(\mathcal{M}_x)
\right|
\leq
\frac{L}{2}
\left\|
\delta\theta_{\mathrm{keep}}(\mathcal{M}_x)
\right\|_2^2.
\label{eq:keep_remainder}
\end{equation}
Similarly,
\begin{align}
\mathcal{L}_{\varnothing}
\left(
\theta+\delta\theta_{\mathrm{con}}(\mathcal{M}_x)
\right)
=
&
\mathcal{L}_{\varnothing}(\theta)
+
\left\langle
g_{\mathrm{free}},
\delta\theta_{\mathrm{con}}(\mathcal{M}_x)
\right\rangle
\nonumber\\
&+
r_{\mathrm{con}}(\mathcal{M}_x),
\label{eq:con_taylor}
\end{align}
where
\begin{equation}
\left|
r_{\mathrm{con}}(\mathcal{M}_x)
\right|
\leq
\frac{L}{2}
\left\|
\delta\theta_{\mathrm{con}}(\mathcal{M}_x)
\right\|_2^2.
\label{eq:con_remainder}
\end{equation}
Subtracting Eq.~\ref{eq:con_taylor} from
Eq.~\ref{eq:keep_taylor} and using
Eq.~\ref{eq:score_in_loss_form} gives
\begin{align}
W_{\theta}(\mathcal{M}_x)
=
&
\left\langle
g_{\mathrm{free}},
\delta\theta_{\mathrm{keep}}(\mathcal{M}_x)
-
\delta\theta_{\mathrm{con}}(\mathcal{M}_x)
\right\rangle
\nonumber\\
&+
r_{\mathrm{keep}}(\mathcal{M}_x)
-
r_{\mathrm{con}}(\mathcal{M}_x).
\end{align}
Setting
\begin{equation}
\mathcal{R}_{\mathcal{M}_x}
=
r_{\mathrm{keep}}(\mathcal{M}_x)
-
r_{\mathrm{con}}(\mathcal{M}_x)
\end{equation}
and applying the triangle inequality yields
Eq.~\ref{eq:relative_remainder_bound}.
\end{proof}

Proposition~\ref{prop:first_order_relative} motivates the optimizer-aware surrogate
\begin{equation}
\widehat W_{\theta}^{\mathrm{upd}}(\mathcal{M}_x)
=
\left\langle
g_{\mathrm{free}},
\delta\theta_{\mathrm{keep}}(\mathcal{M}_x)
-
\delta\theta_{\mathrm{con}}(\mathcal{M}_x)
\right\rangle.
\label{eq:optimizer_aware_appendix_score}
\end{equation}
A positive value predicts that the consolidation update yields a better
memory-free policy than the memory-retained update.

\subsection{Gradient-Based Consolidation Gate}
\label{app:gradient_gate}

\ourmethod approximates the two counterfactual updates using their local loss gradients:
\begin{equation}
g_{\mathrm{keep}}^{\mathcal{M}_x}
=
\nabla_{\theta}
\mathcal{L}_{\mathrm{keep}}^{\mathcal{M}_x}(\theta),
\qquad
g_{\mathrm{con}}^{\mathcal{M}_x}
=
\nabla_{\theta}
\mathcal{L}_{\mathrm{con}}^{\mathcal{M}_x}(\theta).
\end{equation}

\begin{corollary}
\label{cor:gradient_relative}
Suppose both counterfactual updates are approximated by one gradient descent step with the same step size $\eta>0$:
\begin{equation}
\delta\theta_{\mathrm{keep}}(\mathcal{M}_x)
=
-\eta g_{\mathrm{keep}}^{\mathcal{M}_x},
\qquad
\delta\theta_{\mathrm{con}}(\mathcal{M}_x)
=
-\eta g_{\mathrm{con}}^{\mathcal{M}_x}.
\end{equation}
Then the first-order surrogate in
Eq.~\ref{eq:optimizer_aware_appendix_score} becomes
\begin{equation}
\widehat W_{\theta}^{\mathrm{grad}}(\mathcal{M}_x)
=
\eta
\left\langle
g_{\mathrm{free}},
g_{\mathrm{con}}^{\mathcal{M}_x}
-
g_{\mathrm{keep}}^{\mathcal{M}_x}
\right\rangle.
\label{eq:gradient_relative_score_appendix}
\end{equation}
\end{corollary}

\begin{proof}
Substituting the two gradient descent updates into
Eq.~\ref{eq:optimizer_aware_appendix_score} gives
\begin{align}
\widehat W_{\theta}^{\mathrm{upd}}(\mathcal{M}_x)
&=
\left\langle
g_{\mathrm{free}},
-\eta g_{\mathrm{keep}}^{\mathcal{M}_x}
+
\eta g_{\mathrm{con}}^{\mathcal{M}_x}
\right\rangle
\nonumber\\
&=
\eta
\left\langle
g_{\mathrm{free}},
g_{\mathrm{con}}^{\mathcal{M}_x}
-
g_{\mathrm{keep}}^{\mathcal{M}_x}
\right\rangle.
\end{align}
\end{proof}

Since $\eta>0$ is shared by the two counterfactual updates, it does not affect the sign of the comparison. We therefore use
\begin{equation}
S_{\theta}(\mathcal{M}_x)
=
\left\langle
g_{\mathrm{free}},
g_{\mathrm{con}}^{\mathcal{M}_x}
-
g_{\mathrm{keep}}^{\mathcal{M}_x}
\right\rangle
\label{eq:ideal_gradient_score}
\end{equation}
as the local decision statistic for the consolidation gate. Equivalently,
\begin{align}
S_{\theta}(\mathcal{M}_x)
=
\left\langle
g_{\mathrm{free}},
g_{\mathrm{con}}^{\mathcal{M}_x}
\right\rangle-
\left\langle
g_{\mathrm{free}},
g_{\mathrm{keep}}^{\mathcal{M}_x}
\right\rangle.
\label{eq:alignment_difference}
\end{align}
Thus, the gate compares whether the consolidation update is more locally compatible with improving the memory-free policy than the memory-retained update.

\paragraph{Interpretation.}
Since $g_{\mathrm{free}}$, $g_{\mathrm{con}}^{\mathcal{M}_x}$, and
$g_{\mathrm{keep}}^{\mathcal{M}_x}$ are loss gradients, gradient descent moves in their negative directions. A larger
$\langle g_{\mathrm{free}},g_{\mathrm{con}}^{\mathcal{M}_x}\rangle$
indicates stronger local compatibility between the consolidation update and reduction of the memory-free loss. The difference in Eq.~\ref{eq:alignment_difference} therefore determines which of the two update strategies is preferred by the gate.

\subsection{Replay-Based Reference Gradient}
\label{app:replay_gradient}

The ideal memory-free gradient $g_{\mathrm{free}}=\nabla_{\theta}\mathcal{L}_{\varnothing}(\theta)$
would require fresh trajectories sampled from the memory-free policy. Repeating this procedure for every retrieved memory group would be computationally expensive. \ourmethod instead constructs a matched replay gradient from the same memory-guided trajectories by removing the retrieved memory group from the policy context while retaining the logged actions, observations, rewards, and advantages:
\begin{equation}
\widetilde g_{\mathrm{free}}
=
\nabla_{\theta}
\widetilde{\mathcal{L}}_{\mathrm{free}}(\theta).
\label{eq:appendix_replay_gradient}
\end{equation}
The practical decision statistic is therefore
\begin{equation}
S_{\theta}(\mathcal{M}_x)
=
\left\langle
\widetilde g_{\mathrm{free}}^x,
g_{\mathrm{con}}^{\mathcal{M}_x}
-
g_{\mathrm{keep}}^{\mathcal{M}_x}
\right\rangle,
\label{eq:implemented_score_appendix}
\end{equation}
which induces the consolidation gate
\begin{equation}
z(\mathcal{M}_x)
=
\mathbb{I}
\left[
S_{\theta}(\mathcal{M}_x)>\gamma
\right].
\label{eq:appendix_consolidation_gate}
\end{equation}

\begin{proposition}
\label{prop:replay_error}
Let
\begin{equation}
d_{\mathcal{M}_x}
=
\delta\theta_{\mathrm{keep}}(\mathcal{M}_x)
-
\delta\theta_{\mathrm{con}}(\mathcal{M}_x).
\end{equation}
Under the smoothness assumption of
Proposition~\ref{prop:first_order_relative}, define the replay-based estimator
\begin{equation}
\widetilde W_{\theta}(\mathcal{M}_x)
=
\left\langle
\widetilde g_{\mathrm{free}}^x,
d_{\mathcal{M}_x}
\right\rangle.
\end{equation}
Then
\begin{align}
\left|
W_{\theta}(\mathcal{M}_x)
-
\widetilde W_{\theta}(\mathcal{M}_x)
\right|
\leq
&
\frac{L}{2}
\Big(
\left\|
\delta\theta_{\mathrm{keep}}(\mathcal{M}_x)
\right\|_2^2
+
\left\|
\delta\theta_{\mathrm{con}}(\mathcal{M}_x)
\right\|_2^2
\Big)
\nonumber\\
&+
\left\|
g_{\mathrm{free}}^x
-
\widetilde g_{\mathrm{free}}^x
\right\|_2
\left\|
d_{\mathcal{M}_x}
\right\|_2.
\label{eq:full_replay_error_bound}
\end{align}
\end{proposition}

\begin{proof}
From Proposition~\ref{prop:first_order_relative},
\begin{equation}
W_{\theta}(\mathcal{M}_x)
=
\left\langle
g_{\mathrm{free}}^x,
d_{\mathcal{M}_x}
\right\rangle
+
\mathcal{R}_{\mathcal{M}_x}.
\end{equation}
Therefore,
\begin{align}
W_{\theta}(\mathcal{M}_x)
-
\widetilde W_{\theta}(\mathcal{M}_x)
=
&
\left\langle
g_{\mathrm{free}}^x
-
\widetilde g_{\mathrm{free}}^x,
d_{\mathcal{M}_x}
\right\rangle
+
\mathcal{R}_{\mathcal{M}_x}.
\end{align}
Applying the Cauchy--Schwarz inequality together with
Eq.~\ref{eq:relative_remainder_bound} gives
Eq.~\ref{eq:full_replay_error_bound}.
\end{proof}

The first term in Eq.~\ref{eq:full_replay_error_bound} captures the higher-order error of the local approximation, while the second captures the error introduced by replacing the ideal memory-free gradient with matched replay. Reusing the same tasks, trajectories, rewards, and advantages across the three gradients also avoids additional environment interactions and controls variation due to different sampled experiences.

\subsection{Scope of the Consolidation Gate}
\label{app:gate_scope}

The consolidation gate compares two ways of applying the same memory-guided learning signal:
\begin{equation}
\text{remove memory during optimization}
\quad\text{vs.}\quad
\text{retain memory during optimization}.
\end{equation}
Accordingly,
\begin{equation}
z(\mathcal{M}_x)=1
\end{equation}
indicates that the local comparison favors the consolidation update over the memory-retained update. Under the approximation above, this corresponds to predicting
\begin{equation}
J_{\varnothing}
\left(
\theta_{\mathrm{con}}^{+}(\mathcal{M}_x)
\right)
>
J_{\varnothing}
\left(
\theta_{\mathrm{keep}}^{+}(\mathcal{M}_x)
\right).
\end{equation}
It does not imply
\begin{equation}
J_{\varnothing}
\left(
\theta_{\mathrm{con}}^{+}(\mathcal{M}_x)
\right)
>
J_{\varnothing}(\theta).
\end{equation}
Thus, the gate should be interpreted as a relative decision between two memory-conditioned update strategies, rather than as a predictor of absolute post-update improvement.

\section{Experimental Details}
\label{sec:exp_details}

\subsection{Baselines}
We provide additional details on the memory-augmented baselines used in our experiments. These baselines cover different ways of leveraging external experience, ranging from inference-time retrieval to joint memory-augmented policy optimization and distillation. 

\paragraph{ExpeL.} ExpeL~\citep{zhao2024expel} learns from previously collected agent experience without updating the model parameters. It collects trajectories from training tasks and extracts reusable natural-language insights from these experiences. At inference time, relevant insights and past experiences are retrieved and included in the context to guide decision making on new tasks. Thus, the knowledge acquired from experience remains external to the policy and must be accessed through retrieval during deployment. 

\paragraph{Reflexion.} Reflexion~\citep{shinn2023reflexion} improves an agent through verbal self-reflection rather than parameter updates. After receiving task feedback, the agent generates natural-language reflections that summarize observed failures and possible improvements, and stores them in an episodic memory buffer. These reflections are supplied to the agent in subsequent attempts to help it avoid previously observed mistakes. The resulting improvement therefore relies on maintaining reflective memories in the inference context. 

\paragraph{GRPO w/ Memory.} We construct a direct memory-augmented variant of GRPO~\citep{shao2024deepseekmath} using the same external memory bank and retrieval mechanism as \ourmethod. Relevant memories are retrieved and retained in the policy context during reinforcement learning, allowing the policy to optimize its actions while directly conditioning on external guidance. Memory retrieval is also retained at evaluation time. Unlike \ourmethod, this baseline does not selectively remove memories during optimization or explicitly encourage their behaviors to persist without memory. It therefore isolates the benefit of simply combining external memory retrieval with reinforcement learning. 

\paragraph{SkillRL.} SkillRL~\citep{xia2026skillrl} combines reinforcement learning with a dynamically evolving external skill library. It first distills successful and failed interaction trajectories into compact reusable skills and organizes them into a hierarchical SkillBank containing general and task-specific guidance. Relevant skills are adaptively retrieved to condition agent execution, while the skill library is further refined from newly observed failures during reinforcement learning. As a result, the policy and the external skill library co-evolve, with retrieved skills continuing to provide contextual guidance for decision making. 

\paragraph{SDAR.} SDAR~\citep{sdar} uses retrieved skills as privileged training-time guidance for on-policy self-distillation. Specifically, the student policy operates without privileged context, while a teacher branch instantiated from the same policy additionally conditions on retrieved skills. SDAR measures the token-level discrepancy between the student and skill-conditioned teacher and uses a gated self-distillation objective together with the standard GRPO objective to transfer useful teacher guidance into the student policy. Unlike methods that directly retain skills in the inference context, the privileged skills are available only to the teacher during training, and the resulting student is evaluated without them.

\subsection{Memory construction}
\label{sec:mem_construct}

Following prior work on reflection- and experience-based memory construction~\citep{shinn2023reflexion, xia2026skillrl, zhao2024expel}, we build the external memory bank from the model's own task executions. For each task, the model first completes an initial attempt and summarizes the resulting experience into a compact memory card that captures reusable guidance, key procedural steps, and common failure patterns. We then validate the generated memory by retrying the same task with the memory provided in context. If the retry fails, the model reflects on the failure and revises or replaces the current memory card, which is subsequently used for another retry. This iterative validation and refinement process continues for a fixed number of rounds or until the task is successfully completed. Finally, the refined experience is distilled into a compact memory representation, removing instance-specific details while retaining broadly applicable guidance. These memories are retrieved as the top-$3$ entries whose text embeddings are most similar to the question, using the Qwen3-Embedding-0.6B model, and serve as the external memory bank for subsequent training.
\begin{algorithm}[h]
\caption{Iterative Memory Construction}
\label{alg:memory_construction}
\begin{algorithmic}[1]
\Require Task $x$, policy $\pi_\theta$, maximum refinement rounds $R$
\Ensure Distilled memory card $m^\star$

\State Execute $\pi_\theta$ on $x$ to obtain the initial trajectory $\tau_0$
\State Generate an initial memory card
$m \gets \textsc{GenerateMemory}(\tau_0)$

\For{$r = 1, \ldots, R$}
    \State Retry $x$ with $\pi_\theta$ conditioned on $m$ to obtain trajectory $\tau_r$

    \If{$\tau_r$ is successful}
        \State \textbf{break}
    \EndIf

    \State Generate reflection
    $e_r \gets \textsc{Reflect}(\tau_r, m)$
    \State Update the memory card
    $m \gets \textsc{UpdateMemory}(m, e_r, \tau_r)$
\EndFor

\State $m^\star \gets \textsc{Distill}(m)$
\State \Return $m^\star$
\end{algorithmic}
\end{algorithm}

\subsection{Training configuration}
We summarize the main training hyperparameters for ALFWorld and WebShop in Table~\ref{tab:training_config}. Unless otherwise specified, all methods use the same optimization configuration for a fair comparison. We train for 100 optimizer steps with a batch size of 16 and a group size of 8. Each episode is limited to 50 environment steps, with a maximum response length of 512 tokens. We use a learning rate of $1\times10^{-6}$ and a KL coefficient of $0.01$. For \ourmethod, the consolidation criterion is refreshed every 10 optimizer steps, with no memory-free warmup. The same configuration is used for WebShop, except that we set the maximum prompt length to 1,024 tokens.
\begin{table}[h]
\centering
\small
\begin{tabular}{lc}
\toprule
\textbf{Hyperparameter} & \textbf{Value} \\
\midrule
Optimizer steps & 100 \\
Training batch size & 16 \\
Group size & 8 \\
PPO mini-batch size & 128 \\
Maximum response length & 512 \\
Maximum environment steps & 50 \\
Learning rate & $1\times10^{-6}$ \\
KL coefficient & 0.01 \\
Memory-free warmup steps & 0 \\
Screening refresh frequency & Every 10 steps \\
\bottomrule
\end{tabular}
\caption{Training configuration}
\label{tab:training_config}
\end{table}

\section{More experimental results}

\subsection{Additional results on other model families}
\label{sec:deepseek}
\begin{table}[hbpt]
\centering
\small
\setlength{\tabcolsep}{5pt}
\begin{tabular}{lcccccc|c}
\toprule
\textbf{Method}
& \textbf{Place}
& \textbf{Cool}
& \textbf{Clean}
& \textbf{Heat}
& \textbf{Pick2}
& \textbf{Light}
& \textbf{Avg.} \\
\midrule
Base
& 41.4 & 0.0 & 0.0 & 0.0 & 0.0 & 38.1 & 14.9 \\
GRPO
& 70.8 & 42.9 & 54.8 & 30.4 & 0.0 & 44.4 & 44.3 \\
\rowcolor{blue!8}
\textbf{\ourmethod}
& \textbf{79.2} & \textbf{52.4} & \textbf{71.0} & \textbf{34.8}
& \textbf{5.9} & \textbf{66.7} & \textbf{54.5} \\
\bottomrule
\end{tabular}
\caption{Performance comparison on ALFWorld with DeepSeek-R1-Distill-Llama-8B.}
\label{tab:deepseek_alfworld}
\end{table}

\paragraph{Generalization across model families.}
We further evaluate our method on DeepSeek-R1-Distill-Llama-8B to examine whether the benefits of selective memory consolidation transfer beyond the Qwen model family. On ALFWorld, our method improves the average performance from 44.3 with GRPO to 54.5, with consistent gains across nearly all task categories. This result shows that the proposed consolidation strategy is not specific to a particular backbone and can effectively transfer useful memory-induced behaviors into policies with different model architectures and training recipes.

\subsection{Multi-seed evaluation on ALFWorld}
\label{sec:alfworld_multiseed}

We evaluate \ourmethod and GRPO on ALFWorld with Qwen3-4B across multiple
training seeds. Table~\ref{tab:alfworld_multiseed} reports the mean
success rate and standard deviation across seeds.

\begin{table}[h]
\centering
\resizebox{\linewidth}{!}{%
\begin{tabular}{lccccccc}
\toprule
Method & Overall & Place & Cool & Clean & Heat & Pick2 & Light \\
\midrule
GRPO
& 72.64 (2.62) & 94.44 (4.81) & 69.84 (11.00) & \textbf{67.74} (11.18)
& 79.71 (6.65) & 35.29 (5.89) & 81.49 (13.96) \\
\ourmethod
& \textbf{79.85} (1.98) & \textbf{95.83} (4.17) & \textbf{84.13} (5.51)
& 64.50 (5.58) & \textbf{86.97} (7.51) & \textbf{64.70} (11.77)
& \textbf{85.17} (8.46) \\
\bottomrule
\end{tabular}%
}
\caption{Multi-seed results on ALFWorld with Qwen3-4B. }
\label{tab:alfworld_multiseed}
\end{table}

Across the evaluated seeds, \ourmethod achieves a higher mean overall success
rate and a lower overall standard deviation than GRPO. The largest
gains are on Pick2 and Cool, while GRPO achieves a higher mean success
rate on Clean.

\begin{table}[htbp]
\centering
\resizebox{\columnwidth}{!}{
\begin{tabular}{llcccc}
\toprule
\textbf{Benchmark} & \textbf{Method} & \textbf{Accuracy} & $\boldsymbol{\Delta}$ \textbf{vs. GRPO} & \textbf{95\% CI} & \textbf{$p$-value} \\
\midrule

\multirow{4}{*}{ALFWorld}
& GRPO    & 76.9 & --    & --               & --       \\
& SkillRL & 80.6 & 3.7   & [-6.0, 13.4]   & 0.500    \\
& ExpeL   & 45.5 & -31.3 & [-42.5, -21.1] & $<0.001$ \\
& \ourmethod    & 89.6 & 12.7  & [3.7, 21.6]    & 0.006 \\
\midrule

\multirow{4}{*}{WebShop}
& GRPO    & 75.0 & --    & --             & --       \\
& SkillRL & 70.5 & -4.5  & [-7.90, -1.10] & 0.009    \\
& ExpeL   & 43.5 & -31.5 & [-34.10, -28.80] & $<0.001$ \\
& \ourmethod    & 80.1 & 5.1   & [2.31, 8.00]   & $<0.001$   \\
\bottomrule
\end{tabular}
}
\caption{Bootstrap significance test results on ALFWorld and WebShop.}
\label{tab:bootstrap_test}
\end{table}
\subsection{Variance analysis}
\label{sec:variance}

To assess whether the observed performance differences are statistically reliable, we conduct a bootstrap significance test using GRPO as the reference method on Qwen3-8B. As shown in Table~\ref{tab:bootstrap_test}, our method achieves statistically significant improvements over GRPO on both ALFWorld and WebShop. On ALFWorld, our method improves the success rate by 15.0 points, with a 95\% confidence interval of [7.56, 22.49] and $p<0.001$. On WebShop, it yields a 5.1-point improvement, with a 95\% confidence interval of [2.31, 8.00] and $p<0.001$. In comparison, SkillRL does not significantly outperform GRPO on ALFWorld and performs significantly worse on WebShop, while ExpeL is significantly worse than GRPO on both benchmarks. These results provide additional evidence that the gains from our method are robust and unlikely to arise from sampling variability.

\subsection{Sensitivity analysis}
\label{sec:sensitivity}

\begin{wraptable}{r}{0.4\textwidth}
\centering
\small
\setlength{\tabcolsep}{8pt}
\begin{tabular}{cc}
\toprule
\textbf{$k$} & \textbf{ALFWorld} \\
\midrule
1 & 74.6 \\
3 & 82.1 \\
5 & \textbf{84.3} \\
\bottomrule
\end{tabular}
\caption{Sensitivity analysis of $k$ on ALFWorld with Qwen3-4B.}
\label{tab:k_sensitivity}
\end{wraptable}
\paragraph{Sensitivity to the number of retrieved memories.}
We further study the effect of the number of retrieved memories $k$ used during training. Accuracy refers to the accuracy rate for AlfWorld and task score for WebShop dataset. As shown in Table~\ref{tab:k_sensitivity}, increasing $k$ from 1 to 3 substantially improves performance on ALFWorld, while further increasing it to 5 yields a smaller additional gain. This suggests that exposing the policy to a richer set of relevant memories provides more useful consolidation opportunities, but the marginal benefit diminishes as $k$ grows. Overall, the method remains effective across different retrieval sizes, indicating that its performance is not overly sensitive to a particular choice of $k$.

\section{More case studies}

\begin{figure*}[hbpt]
    \centering
    \includegraphics[width=.8\textwidth]{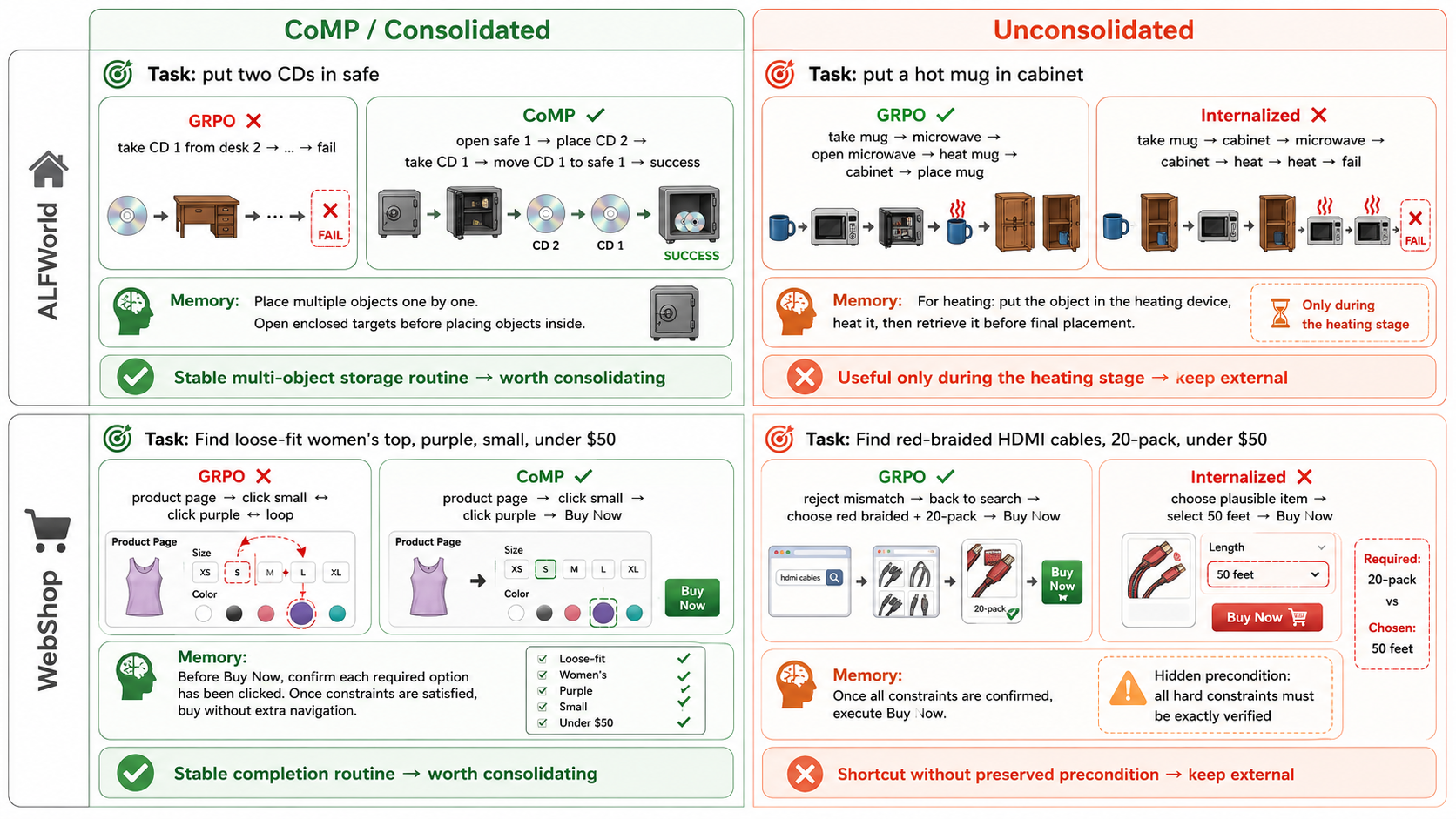}
    \caption{
    Case study of consolidated and unconsolidated memories.}
    \vspace{-5pt}
    \label{fig:case_study}
\end{figure*}

Figure~\ref{fig:case_study} illustrates four representative memory internalization behaviors across ALFWorld and WebShop. The first and third cases show desirable internalization: the learned memory provides reusable procedural structure that corrects GRPO failures, such as decomposing multi-object placement into sequential actions or completing purchase once all required options are verified. The second case highlights a stage-dependent memory whose usefulness is restricted to a specific subgoal; internalizing it as a general action tendency can disrupt the original task progression. The fourth case provides a counterexample in which an overly simplified purchasing heuristic causes the agent to commit before verifying all hard constraints. Together, these examples show that effective consolidation requires not only identifying useful memories, but also preserving the conditions under which their guidance is valid.

\section{Prompts}
Here is the prompt used to reflect on trajectories to extract raw memories and subsequently summarize them into high-level skills.

\begin{table*}[h]
\centering
\small
\begin{tabular}{p{\dimexpr\linewidth-2\tabcolsep}}
\toprule
\begin{minipage}[t]{\linewidth}
\ttfamily

You are an expert \textbf{Strategic Analyst for AlfWorld Agent}. Your goal is to extract high-level \texttt{strategic\_guidelines} focusing on the execution skeleton and error avoidance. First check the trajectory \texttt{Outcome}.\\

\textbf{Case 1: SUCCESS}\\

\textbf{planning\_pattern}: Abstract the successful trajectory into a high-level logical chain using \texttt{->} to separate major steps. Never use specific object or location names. Replace objects with \texttt{[Object\_1]}, \texttt{[Object\_2]}, search areas with \texttt{[Location]}, and fixed destinations with \texttt{[Target\_Location]}.\\

Before interacting with any object, explicitly include its search phase using the form
``Search [Location] where possibly having [Object\_X] -> [Action] [Object\_X]''.
Prefer standard actions such as Acquire, Use, Heat, Cool, Clean, and Place. If multiple objects are in the same location, combine their search phase; otherwise, represent their searches separately. Use ``Navigate to [Target\_Location]'' only when moving to a known appliance or placement destination after obtaining the required object.\\

\textbf{mistakes\_to\_avoid}: Return an empty list \texttt{[]}.\\

\textbf{Case 2: FAILURE}\\

\textbf{planning\_pattern}: Return \texttt{null}.\\

\textbf{mistakes\_to\_avoid}: Identify the root cause of failure and express it as a generalizable rule. Never use specific object or location names; instead use abstract terms such as \texttt{[Target\_Object]}, \texttt{[Similar\_Object]}, \texttt{[Container]}, and \texttt{[Location]}.\\

Each item should contain only:\\
- \texttt{trigger\_condition}: the abstract context where the error occurred.\\
- \texttt{bad\_action}: the abstract incorrect action taken.\\

\textbf{Output Structure:}\\

\{\\
``planning\_pattern'': ``String or null'',\\
``mistakes\_to\_avoid'': [\\
\{\\
``trigger\_condition'': ``Abstract context where the error occurred.'',\\
``bad\_action'': ``Abstract incorrect action.''\\
\}\\
]\\
\}\\

Output ONLY the JSON object with keys \texttt{planning\_pattern} and \texttt{mistakes\_to\_avoid}.\\

\end{minipage} \\
\bottomrule
\end{tabular}
\caption{Prompt template for extracting reusable planning patterns and failure-avoidance memories from ALFWorld trajectories.}
\label{prompt:alfworld_strategic_guidelines}
\end{table*}

\begin{table*}[h]
\centering
\small
\begin{tabular}{p{\dimexpr\linewidth-2\tabcolsep}}
\toprule
\begin{minipage}[t]{\linewidth}
\ttfamily

You are an expert \textbf{Strategic Analyst for a WebShop Autonomous Agent}.\\

Your goal is to extract high-level \texttt{strategic\_guidelines} from a WebShop trajectory. First inspect the trajectory outcome.\\

\textbf{Case 1: Successful Trajectory}\\

\textbf{planning\_pattern}: Abstract the successful trajectory into a reusable high-level logical chain, using \texttt{->} to separate major stages. Use generalized action types such as Form Constraint-Aware Search, Inspect Candidate Products, Verify Required Attributes, Select Required Options, Confirm Constraint Satisfaction, and Purchase Product.\\

When an attribute is verified or selected, annotate the stage with the ATTRIBUTE TYPE (e.g., size, color, material, wattage), but never include specific attribute values, product names, brands, IDs, or exact search queries. Preserve only stages supported by the trajectory. Also preserve step economy: if the agent succeeds after inspecting only a few candidates, do not add unnecessary verification or browsing stages.\\

\textbf{mistakes\_to\_avoid}: Return an empty list: \texttt{[]}\\

\textbf{Case 2: Failed Trajectory}\\

\textbf{planning\_pattern}: Return \texttt{null}.\\

\textbf{mistakes\_to\_avoid}: Identify the root cause of failure as a reusable negative constraint. Each item must contain:\\

- \texttt{trigger\_condition}: The abstract context in which the error occurred.\\
- \texttt{bad\_action}: The incorrect or missing action that caused the failure.\\

\textbf{Check step-budget failure first.} If the agent exhausts its step budget without ever reaching \texttt{click[buy now]} or completing a purchase, explicitly report that it continued searching, browsing, or re-verifying instead of committing to a reasonable candidate before the budget expired. Do not describe this only as generic ``looping.''\\

For other failures, identify concrete causes such as missing required attribute verification, selecting the wrong option, relying only on search-result snippets, failing to verify price, using a poor search query, or purchasing the wrong product variant.\\

Generalize all failures: never include specific product names, brands, IDs, or attribute values. Do preserve the relevant ATTRIBUTE TYPE (e.g., size, color, material, connector type) so that the resulting guideline remains category-specific and reusable.\\

\textbf{Output Structure}\\

\{\\
``planning\_pattern'': ``String or null'',\\
``mistakes\_to\_avoid'': [\\
\{\\
``trigger\_condition'': ``Abstract context where the error occurred.'',\\
``bad\_action'': ``Abstract incorrect action or missing verification.''\\
\}\\
]\\
\}\\

Output ONLY the JSON object with exactly the two keys
\texttt{planning\_pattern} and \texttt{mistakes\_to\_avoid}.\\

\end{minipage} \\
\bottomrule
\end{tabular}
\caption{Prompt template for extracting reusable strategic guidelines from WebShop trajectories.}
\label{prompt:webshop_reflexion}
\end{table*}

\begin{table*}[h]
\centering
\small
\begin{tabular}{p{\dimexpr\linewidth-2\tabcolsep}}
\toprule
\begin{minipage}[t]{\linewidth}
\ttfamily

You are an expert agent-memory summarizer.\\

You will be given a list of \texttt{planning\_pattern} strings extracted from WebShop trajectories. Your job is to produce 5--7 high-level GENERAL MEMORIES that capture common strategies transferable across product types. Each memory should be concise, actionable, and suitable for inclusion in a system prompt.\\

\textbf{Output format} (strict JSON list, no preamble, no markdown fences):\\

[\\
\{\\
``title'': ``<Title Case short name, 3--5 words>'',\\
``principle'': ``<one or two actionable sentences ending with a period>'',\\
``when\_to\_apply'': ``<one sentence describing when to apply the memory>''\\
\},\\
...\\
]\\

\textbf{Constraints:}\\

- Produce 6--8 self-contained memories without bracketed placeholders.\\
- Focus on constraint-aware search, candidate selection, option configuration, attribute and price verification, navigation efficiency, and purchasing decisions.\\
- WebShop has a hard step limit shared across searching, browsing, verification, and purchasing. At least two memories must enforce concrete decisiveness rules that lead to \texttt{click[buy now]} on the best available candidate rather than unnecessary re-searching or re-verification.\\
- Use plain action verbs such as ``click'', ``buy'', ``purchase'', and ``select''; avoid tool-call terminology such as ``execute'', ``invoke'', ``function'', ``trigger'', or ``call''.\\

\end{minipage} \\
\bottomrule
\end{tabular}
\caption{Prompt template for summarizing successful WebShop trajectories into reusable high-level memories.}
\label{prompt:webshop_summary}
\end{table*}

\section{Limitations}
\ourmethod updates the memory-free policy using trajectories collected with external memory. These trajectories can include actions and states that the policy would rarely encounter without memory. The GRPO importance ratio leaves this distribution mismatch uncorrected because its denominator uses the old memory-free policy, while the trajectories were sampled from the memory-conditioned policy. How this mismatch affects consolidation as the two rollout distributions diverge remains open.

\end{document}